\documentclass{IEEEtaes}
\usepackage{color,array,amsthm}
\usepackage{url}

\usepackage{graphicx}
\usepackage{newtxmath}
\usepackage{multirow}

\usepackage{bm}
\usepackage{hyperref}
\hypersetup{hypertex=true, colorlinks=true, linkcolor=blue, anchorcolor=blue, citecolor=blue}

\theoremstyle{definition}
\newtheorem{assumption}{Assumption}
\newtheorem{theorem}{Theorem}
\newtheorem{remark}{Remark}
\newtheorem{discussion}{Discussion}

\begin{document}

\title{Behavior-aware Hybrid Planning and Control Method for Space Robot-Structure Systems with Vibration Suppression}

\author{Le~Zhang}
\member{Student Member,~IEEE}
\affil{Northwestern Polytechnical University, Xi'an, Shaanxi Province,
710129, People's Republic of China}

\author{Junhui~Liu}
\member{Student Member,~IEEE}
\affil{Northwestern Polytechnical University, Xi'an, Shaanxi Province,
710129, People's Republic of China}

\author{Hanlin~Dong}
\member{Member,~IEEE}
\affil{Northwestern Polytechnical University, Xi'an, Shaanxi Province,
710129, People's Republic of China}

\author{Zhiqiang~Ma}
\member{Member,~IEEE}
\affil{Northwestern Polytechnical University, Xi'an, Shaanxi Province,
710129, People's Republic of China}

\author{Panfeng~Huang}
\member{Senior Member,~IEEE}
\affil{Northwestern Polytechnical University, Xi'an, Shaanxi Province,
710129, People's Republic of China}

\receiveddate{Manuscript received XXXXX 00, 0000; revised XXXXX 00, 0000; accepted XXXXX 00, 0000.\\
This study was sponsored by the National Natural Science Foundation of China under Grants 62422316 and Grant 62373305. \\}
\corresp{Corresponding author: Zhiqiang Ma.}

\authoraddress{Authors' addresses: Le~Zhang, Junhui~Liu, Zhiqiang~Ma, and Panfeng~Huang are with Research Center for Intelligent Robotics, School of Astronautics, Northwestern Polytechnical University, Xi'an,
Shaanxi Province 710129, People's Republic of China, (e-mail: zhang.le@mail.nwpu.edu.cn; xs\_liujunhui@163.com; zhiqiangma@nwpu.edu.cn; pfhuang@nwpu.edu.cn); 
Hanlin~Dong is with School of Automation, Northwestern Polytechnical University, Xi'an,
Shaanxi Province 710129, People's Republic of China, (e-mail: hldong1993@foxmail.com).}

\markboth{ZHANG ET AL.}{BEHAVIOR-AWARE HYBRID PLANNING AND CONTROL METHOD}

\maketitle

\begin{abstract}
Large-scale on-orbit assembly tasks present significant challenges for space robot-structure systems (SRSS) due to the inherent strong coupling between rigid manipulator motion and flexible structural dynamics. Conventional decoupled strategies often struggle to reconcile the conflict between agile maneuvering and vibration suppression. To address this, this paper proposes a unified behavior-aware hybrid framework that seamlessly integrates intelligent planning with robust control. The architecture synergizes a deep reinforcement learning (DRL)-based planner with an adaptive feedback optimal controller (AFOC).
Acting as a global decision-maker, the DRL agent proactively synthesizes trajectories that exploit the robot-structure coupling effects, simultaneously satisfying obstacle avoidance constraints and suppressing oscillations at the source. At the execution stage, the AFOC functions as a physically constrained ``active damper''. By formulating online gain tuning as a convex optimization problem with one-step dynamics prediction, it guarantees rigorous stability and robustly dissipates energy from unmodeled disturbances. Numerical simulations validate that the proposed framework achieves a drastic reduction in residual vibration energy while maintaining precise trajectory tracking under model uncertainties.
\end{abstract}


\IEEEpeerreviewmaketitle

\section{Introduction}
\begin{figure}
  \centering
  \includegraphics[width=0.5\textwidth]{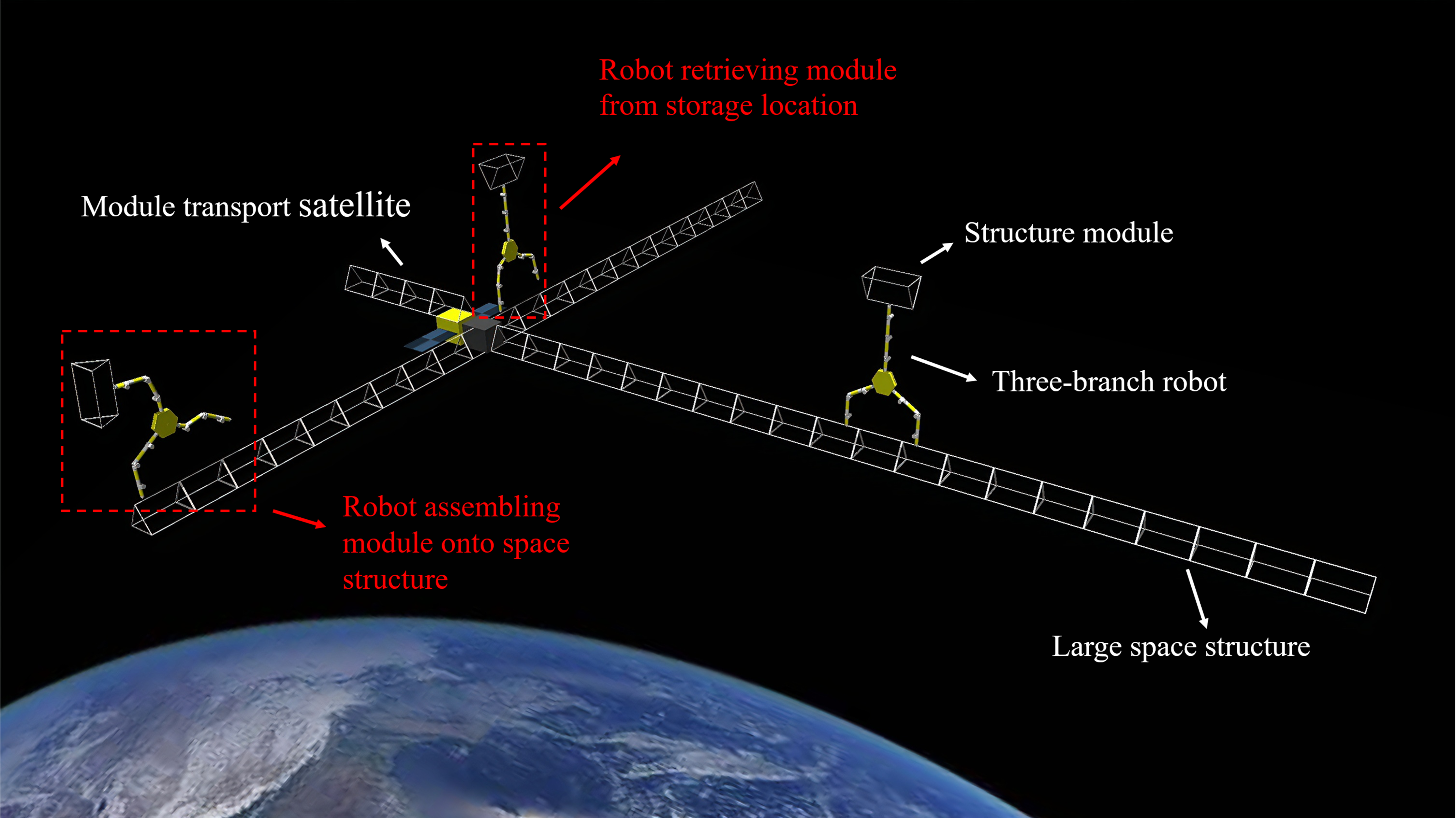}
  \caption{Schematic of the Space Robot-Structure System (SRSS).}
  \label{ffig:system}
\end{figure}

With the escalating demand for large-scale space infrastructure~\cite{Moghaddam2021}, such as ultra-large aperture telescopes~\cite{Xue2021}, gigawatt-level solar power stations~\cite{Yang2020}, and space stations, on-orbit assembly (OOA) has become an inevitable technological choice to overcome the payload fairing size limitations of launch vehicles~\cite{Wu2024}.
Unlike early free-flying manipulators, walking robots, which attach to and traverse the structural surface, are widely regarded as ideal execution agents for such assembly and maintenance tasks due to their ability to provide a stable operating base, superior payload capacity, and extended workspace~\cite{Ji2025,Zi2024}.
Such systems in Fig.~\ref{ffig:system}, composed of flexible base structures and rigid mobile manipulators, are termed the space robot-structure systems (SRSS).

Large-scale space structures typically exhibit characteristics of high flexibility, low stiffness, and low damping~\cite{Li2022}, and any maneuver of the robot, whether base relocation or manipulator actuation, inevitably exerts disturbance forces on the flexible base~\cite{Yang2023}. This phenomenon, known as the rigid-flexible coupling effect, induces continuous low-frequency vibrations throughout the structure. Distinct from terrestrial environments, the vacuum of space lacks aerodynamic damping, causing these induced vibrations to persist or even amplify during robot-structure interaction~\cite{Balas1982}. Consequently, this dynamic coupling significantly degrades motion precision and may lead to system instability, posing a critical threat to mission safety~\cite{Swei2020}.

To address the inherent challenges of SRSS, early research focused on solving decoupled sub-problems, beginning with rigorous dynamics modeling. Building on Shabana's foundational framework for flexible multibody systems~\cite{Shabana1997}, subsequent studies employed methods such as the assumed mode method~\cite{Yang2023} and dynamic substructure method~\cite{Ji2025}, with Zhou \textit{et al.} notably characterizing the time-varying topology of growing structures~\cite{Zhou2024}. Based on these a priori models, mitigation strategies were expanded across multiple dimensions: Ji~\textit{et al}. utilized genetic, A* and conflict-based search algorithms to optimize assembly sequences and paths, while Zhang~\textit{et al}. applied particle swarm optimization (PSO) to determine optimal capture points for the dual-robot transportation of flexible trusses~\cite{Zhang2025}. Alongside these, Jiang~\textit{et al}. and Ren \textit{et al.} advanced pathfinding algorithms e.g., RRT* and multi-objective D* lite to ensure reliable planning amidst environmental uncertainty and dynamic obstacles~\cite{Jiang2022,Ren2022}, alongside passivity-based feedback controllers for stability~\cite{Swei2020}. Although offline planning strategies can effectively navigate environmental unknowns, they heavily rely on model accuracy and struggle to compensate for unmodeled physical disturbances such as thermal vibration~\cite{Li2014}, while traditional feedback control lacks foresight, often requiring high continuous gains that risk exciting high-frequency spillover.

The limitations of the aforementioned decoupled methods stem from their simplified treatment of intrinsic coupling dynamics. These approaches artificially segregate rigid-body motion planning from flexible vibration control, neglecting the complex interaction effects inherent in SRSS. The conflict between planning and control, at its core, represents a profound challenge in reconciling system behaviors across disparate time scales: motion planning necessitates global optimality over a long time horizon subject to strict constraints, whereas motion stabilization demands instantaneous responsiveness to rapidly evolving state dynamics. In the context of trajectory optimization, simultaneously interpreting these distinct dynamic behaviors within a unified framework presents significant theoretical difficulties. Due to the resulting non-convexity and intricate mathematical formulation~\cite{Posa2014}, achieving a seamless integration that balances macroscopic task efficiency with microscopic stability remains a persistent hurdle for researchers.

In response to these limitations, contemporary research has gravitated towards integrated architectures. In the realm of aerial robotics, Zhou~\textit{et al}. introduced RAPTOR, a robust replanning framework that ensures agile and safe flight by explicitly considering kinodynamic constraints and perception awareness~\cite{Zhou2021, Wang2022_GCOPTER}. Sun~\textit{et al}. demonstrated the advantages of integrated planning and control architectures in aerial manipulation, achieving agile maneuvering of underactuated loads by solving a unified optimization problem~\cite{Sun2025}. In the field of legged robotics, Grandia~\textit{et al}. proposed a unified nonlinear model predictive control (NMPC) framework, realizing robust locomotion by directly embedding terrain perception as convex constraints into the whole-body optimization loop~\cite{Grandia2023,Sleiman2021}.
Douglas~\textit{et al}. introduced a hybrid control strategy for walking-assembly space robots, utilizing reinforcement learning to dynamically tune MPC parameters for balancing energy efficiency and task precision~\cite{Douglas2025}.
Janwani~\textit{et al}. introduced ``NaviGait,'' embedding closed-loop stability metrics into deep reinforcement learning  (DRL) to generate dynamically feasible gaits~\cite{Janwani2025}.
Zhuang~\textit{et al}. proposed a deep whole-body parkour framework that seamlessly integrates exteroceptive perception into the motion tracking policy, enabling humanoid robots to perform high-dynamic agility on unstructured terrain through an end-to-end learning approach~\cite{Zhuang2026}.
However, the neglect of flexible vibration suppression hinder the direct application of these methods to SRSS. This necessitates the establishment of an intrinsic behavior-aware mechanism capable of uniformly interpreting both vibration and motion of the SRSS. Such behavior encapsulates a composite state that unifies rigid-body maneuvers with obstacle avoidance constraints and vibration suppression dynamics, simultaneously ensuring motion safety and structural stability.

The performance of feedback control hinges on real-time gain tuning, and the deep fusion of optimization theory with control engineering offers a promising perspective. Convex optimization has been widely adopted in motion planning to address non-convex constraints~\cite{Verscheure2009,Consolini2019,Lu2021,An2023}. In parallel, optimization-based techniques have made strides in online controller adaptation. Notable examples include Kronander~\textit{et al}.'s convex framework for online stiffness modulation~\cite{Kronander2016}, Ames~\textit{et al}.'s control Lyapunov function-based quadratic programs for real-time synthesis~\cite{Ames2017}, and optimization-based variable impedance control for adaptive energy dissipation~\cite{Focchi2016}. Similarly, hybrid zero dynamics (HZD) has proven effective in legged locomotion by enforcing virtual constraints to confine system evolution within lower-dimensional manifolds~\cite{Janwani2025,Hereid2018,Wensing2024}.
Nevertheless, the application of these time-varying optimization frameworks in the context of SRSS presents non-trivial challenges~\cite{Li2021}. The inevitable modal truncation in SRSS inherently omits high-frequency residual dynamics; consequently, enforcing strict geometric invariance on such reduced-order manifolds risks inducing control spillover and instability due to the interaction of truncated modes. Furthermore, the highly coupled rigid-flexible interactions introduce complex strong nonlinearities, which can impose conflicting constraints during rapid maneuvering, complicating the guarantee of solver feasibility and convergence.

Motivated by the preceding discussion, this paper proposes a behavior-aware hybrid framework for SRSS that seamlessly integrates intelligent planning and robust control. By integrating the closed-loop control response into the planning horizon, our framework establishes a bidirectional synergy: the DRL planner proactively learns vibration-suppressing trajectories specifically tailored to the downstream control capabilities, while simultaneously satisfying autonomous obstacle avoidance. At the execution stage, the proposed AFOC formulates online gain tuning as a convex optimization problem. By utilizing a one-step prediction horizon to function as an instantaneous energy regulator, this method fundamentally bypasses the recursive feasibility issues inherent in long-horizon planning under uncertainty. Operating as a physically constrained ``active damper'', this flexible paradigm leverages online convex optimization to construct an adaptive error manifold. By dynamically shaping the error evolution to accommodate model uncertainties, our framework robustly handles the complex rigid-flexible coupling inherent in SRSS.

The main contributions of this paper are summarized as follows: 
\begin{enumerate} 
  \item A unified behavior-aware hybrid framework is proposed. By integrating the closed-loop control response into the planning horizon, the framework enables intelligent planning to explicit adapt to the stabilization characteristics of robust control, effectively resolving the inherent conflict between agile maneuvering and structural stability in SRSS.
  \item A DRL planner is developed to serve as a global decision maker, which proactively exploits robot-structure coupling effects to synthesize vibration-suppressing trajectories with autonomous obstacle avoidance. 
  \item An AFOC method is designed via online convex optimization, which incorporates one-step dynamics prediction to construct algebraic constraints, providing rigorous theoretical stability guarantees while functioning as an ``active damper'' to dissipate energy from unmodeled disturbances.
 \end{enumerate}

The rest of this paper is organized as follows: Section II establishes the coupled dynamic model of the SRSS and formulates the vibration suppression problem. Section III details the design of the AFOC, including the convex formulation of online gain tuning and the theoretical stability analysis. Section IV elaborates on the behavior-aware mechanism, constructing the DRL framework to optimize trajectory parameters. Section V presents comprehensive numerical simulations and comparative analyses to validate the efficacy of the proposed method. Finally, Section VI concludes the paper and outlines future research directions.

\section{System Modeling and Problem Statement}
This section establishes the dynamic model of the SRSS, delineating the governing assumptions for the walking operation. Subsequently, the problems addressed in this work are rigorously formulated.

\subsection{System Description}
As illustrated in Fig.~\ref{ffig:system}, the SRSS comprises a flexible space structure traversed by a three-branch walking robot. The space structure is modeled as a flexible beam subject to fixed-free boundary conditions, while the robot consists of a central base and three identical robotic arms. Each arm functions as a kinematic chain ending in an end-effector that interfaces with the structure, enabling locomotion along the beam's longitudinal axis. As the robot traverses the structure, the dynamic interaction inevitably induces structural vibration.

To characterize the walking operation, the following standing assumptions are adopted:
\begin{assumption}
The locomotion follows a discrete gait cycle where strictly one branch maintains a rigid, non-slip connection with the flexible structure through its walking node (single-support phase), while the remaining branches move freely.
\end{assumption}
\begin{assumption}
The flexible structure is modeled as an Euler-Bernoulli beam. Shear deformation and rotational inertia are neglected, as their contributions to the low-frequency vibration modes of interest are minimal.
\end{assumption}

\subsection{Coupled Dynamic Model}
\begin{figure}
  \centering
  \includegraphics[width=0.49\textwidth]{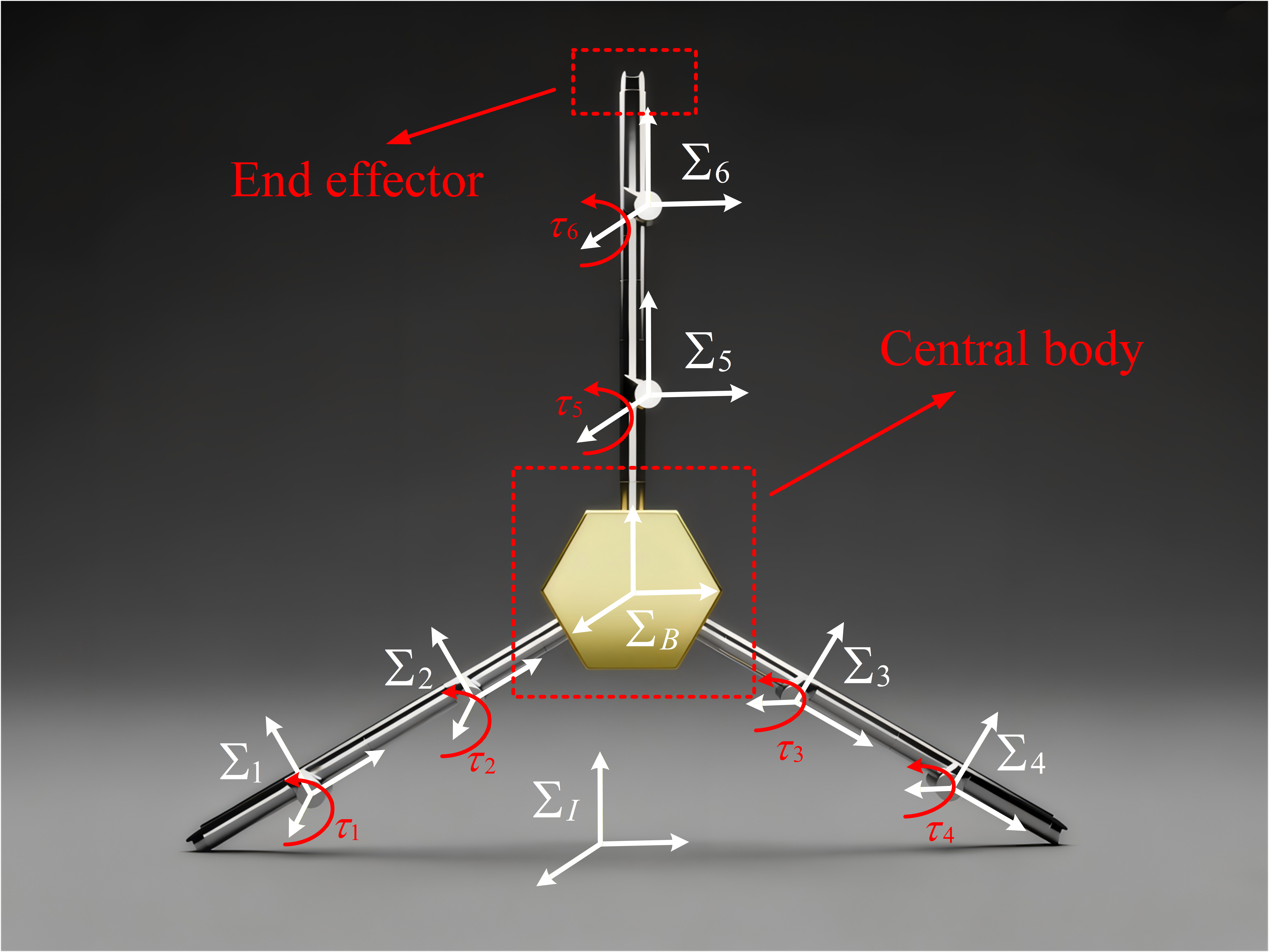}
  \caption{Kinematic configuration of the walking robot.}
  \label{ffig:D_H}
\end{figure}

The three-branch walking robot, depicted in Fig.~\ref{ffig:D_H}, is modeled as a multi-rigid-body system with $n=6$ degrees of freedom (DOF). A body-fixed frame $\{\Sigma_B\}$ is attached to the robot's center of mass, defined relative to the inertial frame $\{\Sigma_I\}$. Similarly, local coordinate frames $\{\Sigma_{i}\}$ are assigned to the $i$-th link of the arms, $i=1,2,\cdots,n$.

The dynamics of the walking robot, accounting for the coupling effects induced by structural vibration, are derived via the Lagrange formulation:
\begin{equation}\label{coupled-dynamics}
  \left[
  \begin{matrix}
    M_{b} & \bm{M}_{bn} \\
    \bm{M}_{bn}^{\top} & \bm{M}_n
  \end{matrix}
  \right]\left[
  \begin{matrix}
    \ddot{w}(t)  \\
    \ddot{\bm{\theta}}(t)
  \end{matrix}
  \right] + \left[
  \begin{matrix}
    C_{b}             & \bm{C}_{bn} \\
    \bm{C}_{bn}^{\top} & \bm{C}_{n}
  \end{matrix}
  \right]\left[
  \begin{matrix}
    \dot{w}(t) \\
    \dot{\bm{\theta}}(t)
  \end{matrix}
  \right]
   = \left[
  \begin{matrix}
     -f_w(t)\\
    \bm{\tau}(t)
  \end{matrix}
  \right]
\end{equation}
where $M_{b}\in\mathbb{R}$ represents the inertia of the flexible structure, $\bm{M}_n\in\mathbb{R}^{n\times n}$ is the inertia matrix of the robot, and $\bm{M}_{bn}\in\mathbb{R}^{1\times n}$ denotes the rigid-flexible coupling inertia. Similarly, $C_{b}$, $\bm{C}_{n}$, and $\bm{C}_{bn}$ represent the coriolis and centrifugal terms for the structure, robot, and coupling effects, respectively. The vector $\bm{\theta}\in\mathbb{R}^n$ denotes the robot's joint angles, while $w\in\mathbb{R}$ characterizes the transverse deformation of the structure. The term $f_w\in\mathbb{R}$ signifies the interaction force exerted by the robot on the structure, and $\bm{\tau}\in\mathbb{R}^n$ represents the control torques.

To capture the continuous dynamics of the flexible structure, the Ritz-Galerkin method~\cite{Swei2020} is employed to approximate the transverse displacement using a finite series of mode shapes:
\begin{equation}\label{vib-approximation}
  w(x,t) \approx \sum\limits_{j=1}^{m}\phi_j(x) p_j(t)
\end{equation}
where $\phi_j(x)$ is the $j$-th mode shape satisfying the boundary conditions, and $p_j(t)$ is the corresponding generalized coordinate. Truncating the series to $m$ modes yields the reduced-order vibration dynamics:
\begin{equation}\label{vibration3}
  \bm{M}_s\ddot{\bm{p}}(t)+\bm{K}_s\bm{p}(t)=\bm{\Phi}(x_r)f_w(t)
\end{equation}
with the system matrices defined as:
\begin{equation*}
  \left\{
  \begin{aligned}
  &\bm{M}_{s}=\rho A\int_0^l\bm{\Phi}^{\top}(x)\bm{\Phi}(x)\text{d}x\\
  &\bm{K}_{s}=EI_b\int_0^l\frac{\text{d}^2 \bm{\Phi}^{\top}(x)}{\text{d}x^2}\frac{\text{d}^2 \bm{\Phi}(x)}{\text{d}x^2}\text{d}x\\
  \end{aligned}
  \right.
\end{equation*}
where $E$, $I_b$, $\rho$, $A$, and $l$ denote the Young's modulus, area moment of inertia, mass density, cross-sectional area, and length of the beam, respectively. The vector $\bm{p}\in\mathbb{R}^m$ contains the generalized modal coordinates. $\bm{M}_s$ and $\bm{K}_s$ are the structural mass and stiffness matrices. The influence vector $\bm{\Phi}(x_r)$, with elements $\Phi_j(x_r)=\phi_j(x_r)$, maps the interaction force $f_w$ at position $x_r$ to the modal space.

By substituting \eqref{vibration3} into \eqref{coupled-dynamics} and utilizing the relationship
\begin{equation}\label{z-matrix}
  {w}(x_r,t)\approx\bm{\Phi}^{\top}(x_r){\bm{p}}(t),\ \ddot{w}(x_r,t)\approx\bm{\Phi}^{\top}(x_r)\ddot{\bm{p}}(t),
\end{equation}
the unified coupled dynamics of the SRSS are derived as:
\begin{equation}\label{coupled-dynamics1}
  \bm{M}\bm{\ddot{q}}(t)+\bm{C}\bm{\dot{q}}(t) + \bm{K}\bm{q}(t)=\bm{F}(t)
\end{equation}
where the generalized state vector is $\bm{q}=[\bm{\theta}^{\top}, \bm{p}^{\top}]^{\top}\in\mathbb{R}^{n+m}$, and the input vector is $\bm{F}= [\bm{\tau}^{\top}, \bm{0}^{\top}]^{\top}$. The aggregate system matrices are explicitly given by:
\begin{align}
  \bm{M} &=\left[\begin{matrix}
          \bm{M}_n & \bm{M}^{\top}_{bn}\bm{\Phi}^{\top}(x_r) \\
          \bm{\Phi}(x_r)\bm{M}_{bn} & \bm{\Phi}(x_r){M}_{b}\bm{\Phi}^{\top}(x_r)+\bm{M}_s
        \end{matrix}
            \right] \\
  \bm{C} &=\left[\begin{matrix}
          {C}_{n} & \bm{C}^{\top}_{bn}\bm{\Phi}^{\top}(x_r) \\
          \bm{\Phi}(x_r)\bm{C}_{bn} & \bm{\Phi}(x_r){C}_{b}\bm{\Phi}^{\top}(x_r)
        \end{matrix}
            \right] \\
  \bm{K} &=\left[\begin{matrix}
          \bm{0}_{n\times n} & \bm{0}_{n\times m} \\
          \bm{0}_{m\times n} & \bm{K}_s
        \end{matrix}
            \right]
\end{align}

\subsection{Problem Statement}
The fundamental challenge addressed in this work is the traversal of flexible space structures by a walking robot, a dynamic regime characterized by severe underactuation and strong rigid-flexible coupling. Without active mitigation, interaction forces can amplify structural vibrations, leading to divergent oscillations that degrade motion precision and compromise mission safety. Consequently, this research focuses on three pivotal scientific questions:
\begin{enumerate}
  \item[Q1:] How to achieve intrinsic vibration suppression solely through motion planning, thereby eliminating the reliance on auxiliary actuators?
  \item[Q2:] How to design an online adaptive mechanism to robustly compensate for model uncertainties via convex gain optimization?
  \item[Q3:] How to synergize low-frequency planning with high-frequency control to simultaneously guarantee structural stability and motion fidelity?
\end{enumerate}

\section{Optimal controller design}
This section presents the AFOC that seamlessly integrates vibration-suppressing trajectory planning with an adaptive feedback control law. By directly addressing the challenges of coupled dynamics and formulating gain tuning as a convex optimization problem, the proposed scheme enables computationally efficient pursuit of optimal tracking performance while guaranteeing rigorous stability bounds.

\subsection{Trajectory planning}\label{planning}
To reconcile strict kinematic boundary constraints with the imperative of structural vibration suppression, this work constructs a hybrid parameterization by augmenting a polynomial baseline with a finite cosine series, thereby simultaneously guaranteeing boundary precision and minimizing structural excitation. Specifically, the desired trajectories for each robotic joint are parameterized as
\begin{equation}\label{5-fourier}
\bm{\theta}_{d}(t)=\sum\limits_{u=0}^5\bm{a}_{u}(t-t_0)^u+\sum\limits_{v=1}^3\bm{\omega}_{v}
\cos\left[k_v(t-t_0)\right]
\end{equation}
where $k_v = {v\pi}/T_0$ is the coefficient in which $t_0$ and $T_0$ represent the start time and total duration of the motion segment, respectively.

The single-step trajectory is synthesized over two consecutive segments, $ab$ and $bc$, spanning the time intervals $[t_0, t_1]$ and $[t_1, t_2]$ with a total duration of $T = 2T_0$. Consequently, the planning coefficients $\bm{a}_u$ and $\bm{\omega}_v$ in \eqref{5-fourier} must satisfy the following boundary conditions:
\begin{equation}\label{boundary-conditions}
\left\{
  \begin{aligned}
&\bm{\theta}_{ab}(t_0) = \bm{\theta}_{t_0}, \  \bm{\theta}_{ab}(t_1) = \bm{\theta}_{bc}(t_1) = \bm{\theta}_{t_1}, \  \bm{\theta}_{bc}(t_2) = \bm{\theta}_{t_2} \\
&\dot{\bm{\theta}}_{ab}(t_0) = \dot{\bm{\theta}}_{bc}(t_2) = 0, \  \dot{\bm{\theta}}_{ab}(t_1) = \dot{\bm{\theta}}_{bc}(t_1) \\
&\ddot{\bm{\theta}}_{ab}(t_0) = \ddot{\bm{\theta}}_{bc}(t_2) = 0, \  \ddot{\bm{\theta}}_{ab}(t_1) = \ddot{\bm{\theta}}_{bc}(t_1)
  \end{aligned}
\right.
\end{equation}
where $\bm{\theta}_{ab} $ and $\bm{\theta}_{bc}$ represent the joint trajectories over segments $ab$ and $bc$, respectively.

\subsection{Adaptive feedback controller design}
Since the manipulator operates under high-rate control, the walking robot can be inertially decoupled from the model of the SRSS in \eqref{coupled-dynamics1}, with its dynamics constructed as
\begin{equation}\label{decoupled-dynamics}
  \bm{M}_n\ddot{\bm{\theta}}(t)+\bm{C}_n\dot{\bm{\theta}}(t)=\bm{\tau}(t)+\bm{\tau}_d(t)
\end{equation}
where $\bm{\tau}_d\in\mathbb{R}^n$ encapsulates the disturbance inputs accounting for the structure coupling effect, parameterized as follows
\begin{equation}\label{disturbance1}
  \bm{\tau}_d(t) = \bm{Y}^{*\top}\bm{\Theta}(t) + \bm{\epsilon}
\end{equation}
in which $\bm{Y}^* \in \mathbb{R}^{p \times n}$ refers to the unknown constant matrix, $\bm{\Theta} \in \mathbb{R}^p$ is a known vector of basis functions, e.g., Chebyshev polynomials, $p$ denotes the number of parameters, and $\bm{\epsilon} \in \mathbb{R}^n$ describes the bounded approximation error, i.e., $\|\bm{\epsilon}\| \leq \epsilon_{\max}$.

Leveraging the dynamics \eqref{decoupled-dynamics} and \eqref{disturbance1}, we design an adaptive feedback controller that achieves full actuation for the manipulator's control task, formulated as
\begin{equation}\label{adaptive-controller}
  \bm{\tau}(t) = \bm{M}_n\left(\ddot{\bm{\theta}}_d(t)-\bm{K}_d\dot{\bm{e}}-\bm{K}_p\bm{e}\right) + \bm{C}_n\dot{\bm{\theta}}(t) - \hat{\bm{Y}}^{\top}(t){\bm{\Theta}}(t)
\end{equation}
where  $\bm{K}_p\in\mathbb{R}^{n\times n}$ and $\bm{K}_d\in\mathbb{R}^{n\times n}$ indicate positive definite proportional and derivative gain matrices, $\hat{\bm{Y}}$ is the adaptive estimate of $\bm{Y}^*$, and $\bm{e} = \bm{\theta}(t) - \bm{\theta}_d(t)$ denotes the joint errors of manipulator from the desired joint angles $\bm{\theta}_d$. To this end, the control law is devised to guarantee asymptotic motion, i.e., $\lim\limits_{t\to\infty}\bm{e}(t)=0$.

By inserting \eqref{adaptive-controller} and \eqref{disturbance1} into \eqref{decoupled-dynamics}, and after simple algebraic manipulations, the feedback error dynamics system can be obtained as
\begin{equation}\label{error_dynamics}
  \ddot{\bm{e}}+\bm{K}_d\dot{\bm{e}}+\bm{K}_p\bm{e}=\bm{M}_n^{-1}\left[\tilde{\bm{Y}}^{\top}(t)\bm{\Theta}(t)+\bm{\epsilon}\right]
\end{equation}

Here, $\tilde{\bm{Y}}(t) = \bm{Y}^*(t) - \hat{\bm{Y}}(t)$ represents the regression matrix estimation error. Notably, the error dynamics \eqref{error_dynamics} depend linearly on the control gains $\bm{K}_p$ and $\bm{K}_d$ enabling the gain tuning problem to be cast as a convex optimization.

Next, we introduce the following adaptation law to update the estimate $\hat{\bm{Y}}(t)$:
\begin{equation}\label{adaptive_law}
  \dot{\tilde{\bm{Y}}}(t) = -\dot{\hat{\bm{Y}}}(t) = -\bm{\Gamma}\bm{\Theta}(t){\bm{s}}^{\top}\bm{M}_n^{-1}
\end{equation}
with $\bm{s}\in\mathbb{R}^n$ denotes the auxiliary error variable featured by
\begin{equation}\label{auxiliary_variable}
  \bm{s} = \dot{\bm{e}} + \bm{\Lambda}\bm{e}
\end{equation}
where $\bm{\Lambda}\in\mathbb{R}^{n\times n}$ and $\bm{\Gamma}\in\mathbb{R}^{p\times p}$ are positive-definite gain matrices to be designed.

In what follows, the analysis will be established that the controller \eqref{adaptive-controller} together with the adaptation law \eqref{adaptive_law} guarantees uniform ultimate boundedness of the tracking error for bounded approximation error~$\bm{\epsilon}$.

\subsection{Stability analysis}
From the foregoing formulation \eqref{adaptive_law}, the proportional and derivative gain matrices can be expressed in the canonical decomposition
\begin{equation}\label{decomposition}
  \bm{K}_p = \bm{K}\bm{\Lambda}, \quad \bm{K}_d = \bm{K} + \bm{\Lambda}
\end{equation}
where $\bm{K}\succ0$ is a positive-definite tuning matrix. This decomposition unifies the gain parametrization under a common basis, thereby facilitating the construction of Lyapunov function and parameter integration.

\begin{theorem}
  \emph{
  Consider the walking robot dynamics in \eqref{decoupled-dynamics} under the adaptive controller \eqref{adaptive-controller} and adaptation law \eqref{adaptive_law}.
  If the control gain matrices $\bm{K}$, $\bm{\Lambda}$, and $\bm{\Gamma}$ are selected to be positive definite, then the closed-loop system is uniformly ultimately bounded. Specifically, the auxiliary error variable $\bm{s}$ converges exponentially to the compact set
  \begin{equation}
    \Omega := \left\{\bm{s} \in \mathbb{R}^n : \|\bm{s}\| \leq \frac{\|\bm{M}_n^{-1}\|\epsilon_{\max}}{\lambda_{\min}(\bm{K})} \right\}
  \end{equation}
  and remains therein for all future time.}
\end{theorem}

\textbf{Proof:}
By substituting \eqref{auxiliary_variable} and \eqref{decomposition} into \eqref{error_dynamics}, one can obtain as
\begin{equation}
    \ddot{\bm{e}}+\left(\bm{K} + \bm{\Lambda}\right)\dot{\bm{e}}+\bm{K}\bm{\Lambda}\bm{e}
    =\dot{\bm{s}} + \bm{K}\bm{s}=\bm{M}_n^{-1}\left[\tilde{\bm{Y}}^{\top}(t)\bm{\Theta}+\bm{\epsilon}\right]
\end{equation}

Accordingly, the error dynamics \eqref{error_dynamics} can be written in the following first-order form:
\begin{equation}\label{first_order}
  \dot{\bm{s}} = -\bm{K}\bm{s} + \bm{M}_n^{-1}\left[\tilde{\bm{Y}}^{\top}(t)\bm{\Theta}+\bm{\epsilon}\right]
\end{equation}

Considering the candidate Lyapunov function as
$ V = \bm{s}^{\top}\bm{s}/2 + \text{tr}\left(\tilde{\bm{Y}}^{\top}\bm{\Gamma}^{-1}\tilde{\bm{Y}}\right)/2$,
we can note that $V>0$, since $\bm{\Gamma}\succ0$.

Subsequently, recalling \eqref{adaptive_law} and \eqref{first_order}, and differentiating $V$ along the trajectories governed by the dynamics in \eqref{decoupled-dynamics} yields
\begin{equation}
\begin{aligned}
  \dot{V} &= \bm{s}^{\top}\dot{\bm{s}} + \text{tr}\left(\tilde{\bm{Y}}^{\top}\bm{\Gamma}^{-1}\dot{\tilde{\bm{Y}}}\right)\\
  &= \bm{s}^{\top}\left(-\bm{K}\bm{s} + \bm{M}_n^{-1}\tilde{\bm{Y}}^{\top}\bm{\Theta}+\bm{M}_n^{-1}\bm{\epsilon}\right) + \text{tr}\left(\tilde{\bm{Y}}^{\top}\bm{\Gamma}^{-1}\dot{\tilde{\bm{Y}}}\right)\\
  &= -\bm{s}^{\top}\bm{K}\bm{s} + \bm{s}^{\top}\bm{M}_n^{-1}\bm{\epsilon}+\text{tr}\left(\bm{s}^{\top}\bm{M}_n^{-1}\tilde{\bm{Y}}^{\top}\bm{\Theta}\right)+ \text{tr}\left(\tilde{\bm{Y}}^{\top}\bm{\Gamma}^{-1}\dot{\tilde{\bm{Y}}}\right)\\
  &= -\bm{s}^{\top}\bm{K}\bm{s} + \bm{s}^{\top}\bm{M}_n^{-1}\bm{\epsilon}
  + \text{tr}\left[\tilde{\bm{Y}}^{\top}\left(\bm{\Gamma}^{-1}\dot{\tilde{\bm{Y}}}+\bm{\Theta}\bm{s}^{\top}\bm{M}_n^{-1}\right)\right]\\
  &\leq -\lambda_{\min}(\bm{K})\|\bm{s}\|^2 + \|\bm{s}\|\|\bm{M}_n^{-1}\|\|\bm{\epsilon}\|\\
  &\leq -\lambda_{\min}(\bm{K})\|\bm{s}\|^2 + \|\bm{s}\|\|\bm{M}_n^{-1}\|\epsilon_{\max}
\end{aligned}
\end{equation}

Due to $\lambda_{\min}(\bm{K})>0$, it follows that when the condition $\|\bm{s}\|>\frac{\|\bm{M}_n^{-1}\|\epsilon_{\max}}{\lambda_{\min}(\bm{K})}$ is satisfied, the Lyapunov function $V$ exhibits convergence over time, which means that
the system states are uniformly ultimately bounded.

This completes the proof.

\begin{remark}
While the stability analysis guarantees uniform ultimate boundedness, the achievable performance is governed by two inherent factors: the non-cancelable approximation error $\epsilon_{\max}$ and the admissible control gains limited by practical constraints. This reveals a fundamental design trade-off: larger gains tighten the error bound but risk actuator saturation and increased sensitivity to noise. Therefore, merely satisfying stability conditions often leads to conservative performance. To systematically navigate this trade-off, the subsequent convex optimization framework (Section~\ref{optimization_section}) directly incorporates motion accuracy, control effort, and all practical constraints, thereby computing the gain pair $(\bm{K}_p,\bm{K}_d)$ that delivers an optimal balance within the stability-guaranteed error corridor.
\end{remark}

\subsection{Online optimization problem}\label{optimization_section}
The optimization problem for the walking robot's controller is formulated to compute the optimal control gains that minimize tracking error under stability constraints while maintaining computational efficiency for online implementation. To this end, equation \eqref{error_dynamics} is enforced as an equality constraint, ensuring that the candidate gains inherently conform to the intrinsic closed-loop error manifold determined by the controller $\bm{\tau}$ and disturbances $\bm{\tau}_d$.
Thus, the online optimization problem given below is structured as a standard nonlinear programming problem (NLP):
\begin{equation}\label{optimization_problem}
  \begin{aligned}
    \min\limits_{\bm{K}_p, \bm{K}_d} \quad & \mathcal{J}\left(\bm{K}_p, \bm{K}_d\right) \\
    \text{s.t.} \quad & \text{Closed-loop error manifold} \\
    & \text{Additional Constraints}
  \end{aligned}
\end{equation}
with $\mathcal{J}(\cdot)$ is the cost function that quantifies the tracking performance, which can be defined as
\begin{equation}
  \begin{aligned}
    \mathcal{J}\left(\bm{K}_p, \bm{K}_d\right) = &\bm{e}^{\top}(t_{k+1})\bm{Q}_e\bm{e}(t_{k+1}) + \dot{\bm{e}}^{\top}(t_{k+1})\bm{Q}_d\dot{\bm{e}}(t_{k+1}) \\
    &+ \lambda_r\left(\|\bm{K}_p\|^2 + \|\bm{K}_d\|^2\right)
  \end{aligned}
\end{equation}
where $\bm{Q}_e\in\mathbb{R}^{n\times n}$ and $\bm{Q}_d\in\mathbb{R}^{n\times n}$ are positive definite weighting matrices that prioritize position and velocity errors, respectively, and $\lambda_r\in\mathbb{R}^+$ is a regularization parameter that penalizes excessively large gain values to prevent aggressive control actions.

Now, let us approximate the system state at the next time instant $t_{k+1}$ by a second-order Taylor expansion about $t_k$, constructed as follows:
\begin{equation}\label{taylor_expansion}
  \left\{
  \begin{aligned}
    \dot{\bm{e}}(t_{k+1}) &= \dot{\bm{e}}(t_k) + \ddot{\bm{e}}(t_k)\Delta t + \mathcal{O}(\Delta t^2 )\\
    \bm{e}(t_{k+1}) &= \bm{e}(t_k) + \dot{\bm{e}}(t_k)\Delta t + \frac{1}{2}\ddot{\bm{e}}(t_k)\Delta t^2 + \mathcal{O}(\Delta t^3 )
  \end{aligned}
  \right.
\end{equation}
where $\Delta t = t_{k+1} - t_k$ is the sampling interval between two consecutive time steps, and $\mathcal{O}(\Delta t^2)$ and $\mathcal{O}(\Delta t^3)$ are higher-order terms for $\Delta t$.

Revisiting the close-loop error manifold in \eqref{error_dynamics}, it can be rearranged as
\begin{equation}\label{equality_constraint}
  \ddot{\bm{e}}(t)=-\bm{K}_d\dot{\bm{e}}(t)- \bm{K}_p\bm{e}(t) + \bm{\delta}(t)
\end{equation}
where $ \bm{\delta}(t)=\bm{M}_n^{-1}\left[\tilde{\bm{Y}}^{\top}(t)\bm{\Theta}(t)+\bm{\epsilon}\right]$ denotes the residual disturbance term that is not completely eliminated by the adaptive law.

For computational tractability, we construct the diagonal gain matrices \(\bm{K}_p=\text{diag}\{\bm{k}_p\}\) and \(\bm{K}_d=\text{diag}\{\bm{k}_d\}\) from the tunable positive vectors \(\bm{k}_p, \bm{k}_d \in \mathbb{R}^n\), yielding the following equivalence:
\begin{equation}\label{equivalence}
  \bm{K}_p \bm{e}(t_k) = \text{diag}\{\bm{e}(t_k)\} \bm{k}_p, \quad \bm{K}_d \dot{\bm{e}}(t_k) = \text{diag}\{\dot{\bm{e}}(t_k)\} \bm{k}_d.
\end{equation}

Keeping \eqref{taylor_expansion}, \eqref{equality_constraint}, and \eqref{equivalence} in mind, where higher-order terms are neglected, the optimization problem in \eqref{optimization_problem} can be finally reformulated as a standard NLP with decision variables \(\bm{k}_p\) and \(\bm{k}_d\):
\begin{equation}\label{final_optimization}
  \begin{aligned}
    \min\limits_{\bm{k}_p, \bm{k}_d} \quad & \mathcal{J}\left(\bm{k}_p, \bm{k}_d\right) \\
    \text{s.t.} \quad & \dot{\bm{e}}(t_{k+1}) \approx \dot{\bm{e}}(t_k) + \ddot{\bm{e}}(t_k)\Delta t \\
    & \bm{e}(t_{k+1}) \approx \bm{e}(t_k) + \dot{\bm{e}}(t_k)\Delta t + \frac{1}{2}\ddot{\bm{e}}(t_k)\Delta t^2 \\
    &\ddot{\bm{e}}(t_k) = -\text{diag}\{\dot{\bm{e}}(t_k)\} \bm{k}_d - \text{diag}\{\bm{e}(t_k)\} \bm{k}_p + \bm{\delta}(t_k)\\
    & \bm{k}_{p,\min} \leq \bm{k}_p \leq \bm{k}_{p,\max} \\
    & \bm{k}_{d,\min} \leq \bm{k}_d \leq \bm{k}_{d,\max}
  \end{aligned}
\end{equation}

Next, we prove that the NLP \eqref{final_optimization} is a convex QP with linear constraints.

\begin{theorem}
\emph{The constrained optimization represented in \eqref{final_optimization} is a convex quadratic program.}
\end{theorem}

\textbf{Proof}:
Letting $\bm{x}=[\bm{k}_p^\top, \bm{k}_d^\top]^\top\in\mathbb{R}^{2n}$ be the new optimization variable, the NLP \eqref{final_optimization} can be rewritten in the canonical form:
\begin{equation}
  \begin{aligned}
    \min\limits_{\bm{x}} \quad & \mathcal{J}(\bm{x}) = \frac{1}{2}\bm{x}^{\top}\bm{H}\bm{x} + \bm{f}\bm{x} + \bm{c} \\
    \text{s.t.} \quad & \bm{x}_{\min} \leq \bm{x} \leq \bm{x}_{\max}
  \end{aligned}
\end{equation}
with
  \begin{align}
    &\bm{H} = \bm{A}^{\top}\bm{Q}\bm{A} + \lambda_r\bm{I}_{2n}, \quad
    \bm{f} = 2\bm{b}^{\top}\bm{Q}\bm{A}, \quad
    \bm{c} = \bm{b}^{\top}\bm{Q}\bm{b}\label{proof_result}\\
    &\bm{A} = \left[
    \begin{matrix}
      -\text{diag}\{\bm{e}(t_k)\}\Delta t& -\text{diag}\{\dot{\bm{e}}(t_k)\}\Delta t \\
      -\frac{1}{2}\text{diag}\{\bm{e}(t_k)\}\Delta t^2 & -\frac{1}{2}\text{diag}\{\dot{\bm{e}}(t_k)\}\Delta t^2
    \end{matrix}
    \right]\\
    &\bm{b} = \left[
    \begin{matrix}
      \dot{\bm{e}}(t_k) + \bm{\delta}(t_k)\Delta t \\
      \bm{e}(t_k) + \dot{\bm{e}}(t_k)\Delta t + \frac{1}{2}\bm{\delta}(t_k)\Delta t^2
    \end{matrix}\right], \
    \bm{Q} = \left[
    \begin{matrix}
      \bm{Q}_d & \bm{0} \\
      \bm{0} & \bm{Q}_e
    \end{matrix}
    \right]
  \end{align}
where $\bm{I}_{2n}$ is the $2n$-dimensional identity matrix.

Given $\bm{Q}\succ0$ and the regularization coefficient $\lambda_r>0$ in \eqref{proof_result}, the Hessian matrix $\bm{H}=\bm{A}^{\top}\bm{Q}\bm{A} + \lambda_r\bm{I}_{2n}$ is also positive definite. Consequently, the objective function $\mathcal{J}(\bm{x})$ is strictly convex, and together with the convex polyhedral constraints, the NLP \eqref{final_optimization} constitutes a strictly convex quadratic program, which guarantees the existence of a unique global optimum.

This completes the proof.

\section{Behavior-aware mechanism for SRSS}\label{Behavior}
In this section, we propose a behavior-aware hybrid planning and control framework that systematically integrates motion planning and control with vibration suppression. This architecture is designed to resolve coupled dynamics issues, thereby establishing an efficient and precise autonomous strategy for large-scale space assembly missions.

The vibration-suppression objective is grounded in the mechanism of joint-induced structural excitation. Recalling the coupled SRSS dynamics in \eqref{coupled-dynamics1}, we obtain:
\begin{equation}\label{coupled_flexible_dy}
\bm{M}_a \ddot{\bm{p}} + \bm{C}_a \dot{\bm{p}} + \bm{K}_s \bm{p} = -\bm{\Phi}(x_r) \left( \bm{M}_{bn} \ddot{\bm{\theta}} + \bm{C}_{bn} \dot{\bm{\theta}} \right).
\end{equation}
Here, the matrices $\bm{M}_a = \bm{\Phi}(x_r) M_b \bm{\Phi}^{\top}(x_r) + \bm{M}_s$ and $\bm{C}_a = \bm{\Phi}(x_r) C_b \bm{\Phi}^{\top}(x_r)$ represent the coupled modal mass and damping operators, respectively. The modal response $\bm{p}(t)$ is obtained by solving this equation, where the forcing terms on the right-hand side depend on the joint states $\dot{\bm{\theta}}(t)$ and $\ddot{\bm{\theta}}(t)$, which are themselves derived from the robot's dynamic model in \eqref{decoupled-dynamics}. This modal solution is then mapped to the physical vibration response $w(t)$ via the coordinate transformation specified in \eqref{z-matrix}.

Notably, the mapping between the open-loop trajectory parameters $(\bm{a}_u, \bm{\omega}_v)$ and the resultant vibration $w(t)$ emerging from the closed-loop system is highly nonlinear and difficult to characterize explicitly. This complexity motivates the adoption of a data-driven optimization mechanism. Consequently, a deep reinforcement learning (DRL) approach is developed to implicitly capture this mapping and synthesize joint trajectories that actively mitigate vibration.

For the formalization of this DRL-based optimization, the trajectory planning problem is cast as a finite Markov decision process (MDP), represented by the tuple $\mathcal{M} = \langle \mathcal{S}, \mathcal{A}, \mathcal{P}, \mathcal{R} \rangle$. Here, the discrete step index $z$ corresponds to each motion segment.
The state $\bm{\xi}_z \in \mathcal{S}$ at the start of segment $z$ is defined as $[\bm{\theta}_z^{\top}, \bm{p}_z^{\top}, w_z, \dot{\bm{\theta}}_z^{\top}, \dot{\bm{p}}_z^{\top}, \dot{w}_z]^\top$, while the action $\bm{\alpha}_z \in \mathcal{A}$ represents a normalized perturbation applied to the trajectory parameters within a feasible region.
The baseline referenced parameterization is further adopted to confine the search space to a localized region around the nominal gait, thereby facilitating rapid convergence under complex system dynamics. The actual planning parameter vector $\bm{\vartheta}_z$ for the $z$-th motion segment is synthesized by superimposing the scaled action onto the nominal baseline $\bm{\vartheta}_{\text{nom}}$, formulated as
\begin{equation}\label{action_mapping}
    \bm{\vartheta}_z = \bm{\vartheta}_{\text{nom}} + \bm{\Lambda}_{\alpha} \cdot \bm{\alpha}_z
\end{equation}
where $\bm{\vartheta}_{\text{nom}}$ represents the nominal parameters detailed in Section~\ref{planning}, and $\bm{\Lambda}_{\alpha}$ is a diagonal scaling matrix defining the permissible exploration range for each parameter dimension.

 The state transition $\mathcal{P}: \mathcal{S} \times \mathcal{A} \rightarrow \mathcal{S}$ results from integrating the closed-loop dynamics over the segment duration, and the reward function $\mathcal{R}: \mathcal{S} \times \mathcal{A} \rightarrow \mathbb{R}$ provides a scalar performance metric to guide the policy toward vibration suppression. Employing the closed-loop dynamics in \eqref{decoupled-dynamics} and \eqref{coupled_flexible_dy}, together with the proposed adaptive controller, the state transitions are derived as:
\begin{equation}\label{state_transition}
  \bm{\xi}_{z+1} = \mathcal{P}(\bm{\xi}_z, \bm{\alpha}_z).
\end{equation}
where $\bm{\alpha}_z=\left[\bm{a}_{uz}^{\top}, \bm{\omega}_{vz}^{\top}\right]^{\top}$ can be regarded as the action applied at time $zT$.
From \eqref{error_dynamics}, it is known that
\begin{equation}\label{ddot}
      \ddot{\bm{\theta}}=\bm{g}(\bm{\alpha},\bm{\xi})+\bm{\delta},\
      \ddot{\bm{p}}=  -\bm{M}_a^{-1}\bm{h}(\bm{\xi}),\
      \ddot{w}= \bm{\Phi}^{\top}(x_r)\ddot{\bm{p}}
\end{equation}
where $\bm{g}(\bm{\alpha},\bm{\xi})$ and $\bm{h}(\bm{\xi})$ are nonlinear functions determined by
\begin{equation}\label{nonlinear_function}
  \left\{
  \begin{aligned}
      &\bm{g}(\bm{\alpha},\bm{\xi}) = \ddot{\bm{\theta}}_d(\bm{\alpha})-\bm{k}_d\dot{\bm{e}}(\bm{\alpha},\bm{\xi})-\bm{k}_p\bm{e}(\bm{\alpha},\bm{\xi})\\
      &\bm{h}(\bm{\xi})= \bm{C}_a \dot{\bm{p}} + \bm{K}_s \bm{p}+\bm{\Phi}(x_r) \left[ \bm{M}_{bn} (\bm{g}+\bm{\delta}) + \bm{C}_{bn} \dot{\bm{\theta}} \right]\\
  \end{aligned}
  \right.
\end{equation}

Based on \eqref{state_transition}, \eqref{ddot}, and \eqref{nonlinear_function}, the state transition is reformulated as
\begin{equation}\label{state_transition_final1}
  \begin{aligned}
  \mathcal{P}(\bm{\xi}_z, \bm{\alpha}_z) &= \bm{\xi}_z+
  \int_{zT}^{zT+T}\biggl[\dot{\bm{\theta}}^{\top},\dot{\bm{p}}^{\top},\dot{w},\bm{g}^{\top}(\bm{\alpha},\bm{\xi})+\bm{\delta}^{\top},\\
  &\quad - \bm{M}_a^{-1}\bm{h}^{\top}(\bm{\xi}), \bm{\Phi}^{\top}(x_r)\left(-\bm{M}_a^{-1}\bm{h}(\bm{\xi})\right) \biggr]^{\top}\text{d}\iota
  \end{aligned}
\end{equation}

The reward $r_z$ at time step $z$ is formulated as a composite function:
\begin{equation}
\label{eq:total_reward}
r_z = r_{\text{vib}} + r_{\text{reg}} + r_{\text{bonus}}
\end{equation}
where $r_{\text{vib}}$ denotes the primary vibration suppression objective, $r_{\text{reg}}$ represents regularization terms for control smoothness, and $r_{\text{bonus}}$ is a sparse incentive for high-precision performance.

The vibration suppression term $r_{\text{vib}} $ is derived from the time-averaged vibration energy density over the control interval $T$, formulated as:
\begin{equation}
r_{\text{vib}} = -\ln \left( \alpha_{\text{vib}} \cdot \mathcal{E}_z + \Delta \right)
\end{equation}
where $\alpha_{\text{vib}}$ is a scaling factor and $\Delta$ is a small constant for numerical stability. The energy metric $\mathcal{E}_z$ is defined as:
\begin{equation}
\mathcal{E}_z = \frac{1}{T} \int_{zT}^{zT+T} \left( w(\tau)^2 + \lambda_{\dot{w}} \dot{w}(\tau)^2 \right) d\tau
\end{equation}
Here, $w(\tau)$ and $\dot{w}(\tau)$ represent the vibration and velocity of the contact point at time $\tau$. The coefficient $\lambda_{\dot{w}}$ balances the trade-off between minimizing potential energy and kinetic energy. 

To ensure the physical realizability of the generated trajectories and prevent high-frequency control chatter, a regularization term $r_{\text{reg}}$ is introduced:
\begin{equation}
r_{\text{reg}} = - \eta_{\text{sm}} \| \bm{\alpha}_z - \bm{\alpha}_{z-1} \|^2 - \eta_{\text{dev}} \| \bm{\alpha}_z \|^2 - \eta_{\text{acc}} \max(|\ddot{\bm{\theta}}|)
\end{equation}
where $\bm{\alpha}_z $ is the action vector. The term $\| \bm{\alpha}_z - \bm{\alpha}_{z-1} \|^2$ serves as a smoothness penalty, effectively acting as a low-pass filter to ensure continuous parameter evolution. 

The bonus term $r_{\text{bonus}}$ provides a sparse incentive for high-precision performance, assigned when the vibration potential energy successfully satisfies a convergence threshold $\delta_{\text{E}}$:
\begin{equation}
r_{\text{bonus}} = 
\begin{cases} 
C_{\text{bonus}}, & \text{if Potential energy} < \delta_{\text{E}} \\
0, & \text{otherwise}
\end{cases}
\end{equation}
where $C_{\text{bonus}}$ is a constant reward. This term guides the agent to prioritize achieving and maintaining the target quiescent state.
The weighting coefficients $\alpha_{\text{vib}}, \lambda_{\dot{w}}, \eta_{\text{sm}}, \eta_{\text{dev}}, \eta_{\text{acc}}$ are hyperparameters determined by the specific experimental setup.

The robot's link structure is approximated as a set of spatial line segments $\mathcal{B} = \{ \bm{\beta}_k \}_{k=1}^N$ for online safety verification. Each segment $k$ is parameterized by joint endpoints $\bm{\gamma}_k$ and $\bm{\varpi}_k$ as $\bm{\beta}_k(u) = \bm{\gamma}_k + u(\bm{\varpi}_k - \bm{\gamma}_k)$ for $u \in [0,1]$. Based on this geometric model, the system computes the minimum Euclidean distance $d(\bm{\beta}_i, \bm{\beta}_j)$ between segments.
The system registers a self-collision whenever the distance $d_{\text{self}}$ between either end-effector and any non-adjacent link drops below the safety threshold $\delta_{\text{self}}$. For environmental interaction, we model the support beam as a central axis $\mathcal{L}$ extending along the $x$-direction. Incorporating a vertical offset $z_{\text{offset}}$ accounts for the inherent geometric height of the robot’s walking nodes. Consequently, the controller detects an environmental collision if the minimum distance $d_{\text{beam}}$---measured from the end-effector's swept trajectory over a temporal window to the axis---falls below the designated threshold $\delta_{\text{beam}}$.

The deep deterministic policy gradient (DDPG) algorithm is employed as the training approach for the MDP $\mathcal{M}$ formulated in the previous section. In the DDPG framework, the optimal policy $\pi^*:\mathcal{S}\to\mathcal{A}$ is defined as
\begin{equation}\label{the optimal policy}
  \pi^*(\bm{\xi}) = \arg\max\limits_{\bm{\alpha}} {Q}(\bm{\xi}, \bm{\alpha})
\end{equation}
where the action-value function ${Q}:\mathcal{S}\times\mathcal{A}\to\mathbb{R}$ at the time $kT$ is given by
\begin{equation}\label{the action-value function}
  {Q}(\bm{\xi}_k, \bm{\alpha}_k) = \mathbb{E}_{\mathcal{P}}\left[\gamma_q{Q}(\bm{\xi}_{k+1},\bm{\mu}(\bm{\xi}_{k+1};{\theta}^{\mu}))+r(k)\right]
\end{equation}
where $\gamma_q\in(0,1)$ is the discount factor, and $\bm{\mu}(\bm{\xi};\bm{\theta}^{\mu})$ is the actor network parameterized by ${\theta}^{\mu}$ that maps the state $\bm{\xi}$ to the action $\bm{\alpha}$:
\begin{equation}\label{the actor network}
 \bm{\alpha}_z = \bm{\mu}(\bm{\xi}_z;{\theta}^{\mu})
\end{equation}
Here, ${\theta}^{\mu}$ represents the parameters of the actor network. The policy is iteratively improved by maximizing the estimated Q-value
\begin{equation}\label{policy improvement}
  {\theta}^{\mu} = \arg\max\limits_{{\theta}^{\mu}} \mathbb{E}_{\bm{\xi}\sim\mathcal{D}}\left[{Q}(\bm{\xi}, \bm{\mu}(\bm{\xi};{\theta}^{\mu});{\theta}^{Q})\right]
\end{equation}
where, the action-value function ${Q}(\bm{\xi}, \bm{\alpha};{\theta}^{Q})$ is approximated by the critic network parameterized by ${\theta}^{Q}$, and $\mathcal{D}$ denotes the experience replay buffer storing the transition samples $(\bm{\xi}_k, \bm{\alpha}_k, r_k, \bm{\xi}_{k+1})$.

During the training process, it is necessary to establish a reasonable termination condition to avoid wasting computational resources and ensure that parameter exploration remains within a feasible range. The specific settings are as follows:
\begin{equation}
  \text{done}=
  \left\{
    \begin{aligned}
      &\text{True}, \quad \text{if Collision  or } z_{\text{step}} > M_{\text{step}}  \\
      &\text{False}, \quad \text{otherwise}
    \end{aligned}
  \right.
\end{equation}
where $z_{\text{step}}$ is the current step number in the episode, and $M_{\text{step}}$ is the maximum allowable steps per episode. When $z_{\text{step}}$ exceeds $M_{\text{step}}$, the system state is reset to the initial condition to commence a new episode.
Thus, the training process is divided into multiple episodes, each consisting of a maximum of $M_{\text{step}}$ steps. The actions are governed dynamically based on the current step state, thereby enabling the behavior-aware planning mechanism of the walking robot.
A collision penalty $r_{\text{coll}}$ or a task failure penalty $r_{\text{fail}}$ is imposed upon termination to discourage unsafe or unsuccessful behaviors.
It is worth noting that due to the introduction of the collision condition, the exploration process in the early stages often fails to reach $M_{\text{step}}$ and is prematurely terminated until the agent eventually acquires an autonomous collision avoidance policy.

\begin{figure*}[htbp]
  \centering
  \includegraphics[width=0.98\textwidth]{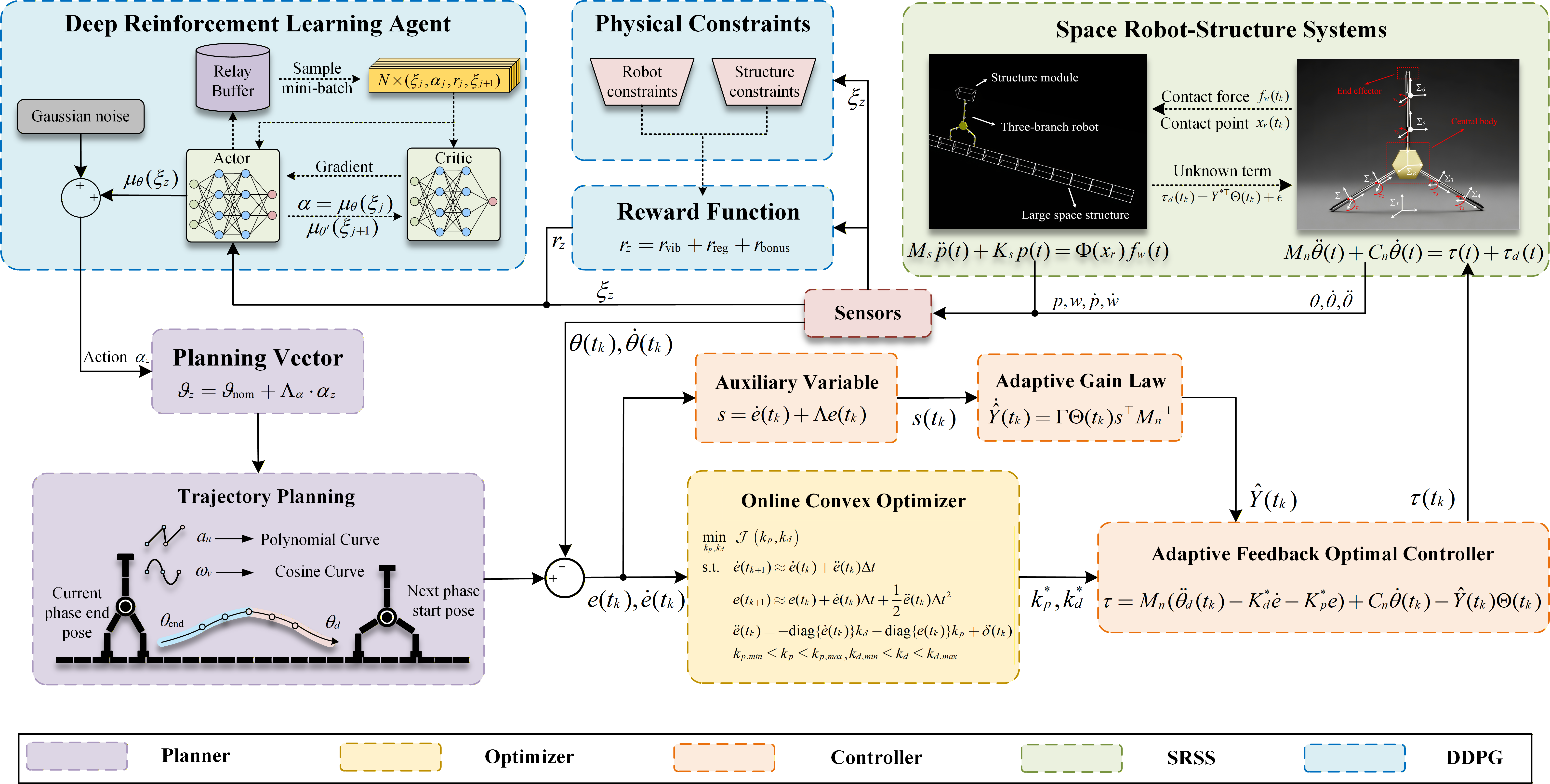}
  \caption{Behavior-aware hybrid planning and control method diagram}
  \label{ffig:framework}
\end{figure*}

The MDP is formulated as follows: First, the training policy generates a new set of planning parameters based on the current state; then, the next system state is obtained by the controller with new planning parameters and dynamic model of the SRSS; finally, the current state is assessed using the predefined reward function to provide the corresponding reward signal. This process is iteratively executed until the termination condition is satisfied. The overall framework of the proposed behavior-aware method is illustrated in Fig.~\ref{ffig:framework}.

\section{Numerical simulations}
\begin{figure}[htbp]
  \centering
  \includegraphics[width=0.48\textwidth]{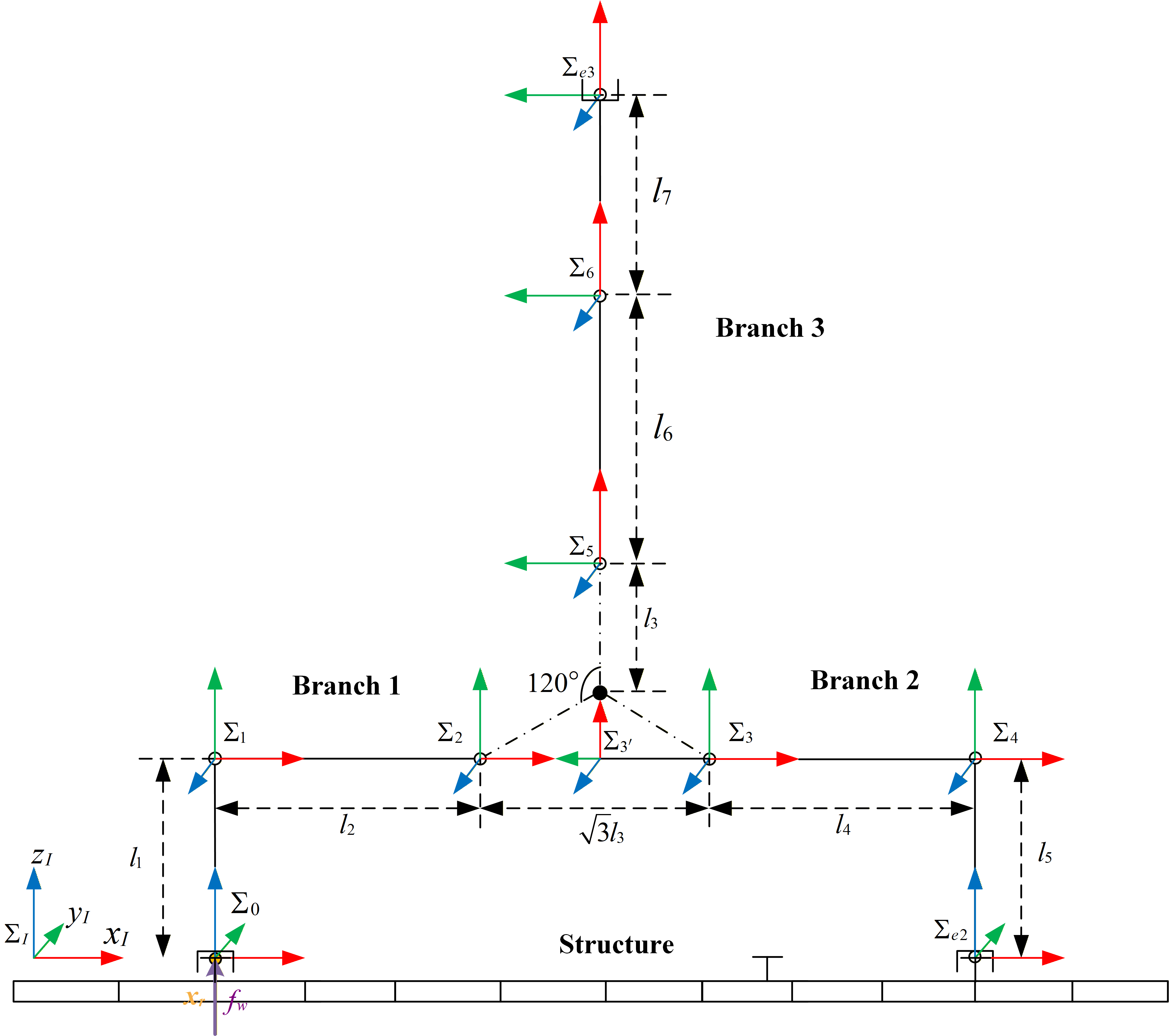}
  \caption{The home position and coordinate frames of the three-branch walking robot}
  \label{ffig:simplify-D_H}
\end{figure}

This section presents numerical simulations results of the proposed behavior-aware hybrid planning and control framework for the space robot-structure system.
The walking robot in Fig.~\ref{ffig:D_H} equipped with three branched manipulators, whose home position and coordinate frames are shown in Fig.~\ref{ffig:simplify-D_H}, is considered here to validate the effectiveness of the proposed method. Note that, for the presented coordinate frames, the red, green, and blue arrowed lines denote the $x$,$ y$, and $z$ axes, respectively.

\begin{figure*}[htbp]
  \centering
  \includegraphics[width=0.99\textwidth]{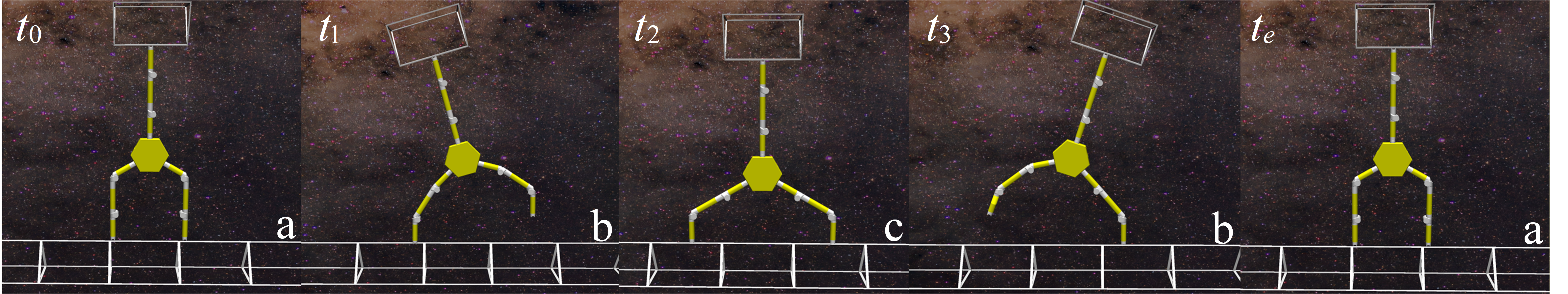}
  \caption{The caterpillar gait of one complete cycle}
  \label{fig:caterpillar_gait}
\end{figure*}

The dynamic parameters of the walking robot and the flexible structure are respectively provided in Tables~\ref{ttab:robot} and \ref{ttab:structure}, while the modified Denavit-Hartenberg (MD-H) parameters of the robot are listed in Table~\ref{tab:DH-transformation}, and the center of mass of each link is assumed to be located at the midpoint of the link.
To intuitively demonstrate the dynamic interaction between the robot and the flexible structure, this study employs a caterpillar gait that constrains the robot's motion to the $z_I$-$x_I$ plane, shown in Fig.~\ref{fig:caterpillar_gait}.  A complete gait cycle, with a duration of $2T$, comprises two distinct phases: the forward extension of Branch 2 during the first half-period, followed by the retraction of Branch 1 in the second half.
Given the robot's compact dimensions, this analysis considers symmetrical joint configurations during extension and retraction. The model neglects structural vibrations' impact on contact walking nodes positions to maintain computational focus. Table~\ref{tab:walking} presents the specific joint angle profiles for this gait.
\begin{table}[htbp]
  \centering
  \caption{Dynamic parameters of the walking robot}
  \label{ttab:robot}
  \begin{tabular}{l@{\qquad\,}c@{\qquad\,}c@{\qquad\,}c@{\qquad\,}c}
    \hline\hline
    Parameters    & Link 1,5,7    &Link 2,4,6      &Center 3    \\ \hline
    $m_i$(kg)     & 3.75          &2.47            &4.05    \\
    $l_i$(m)      & 0.15          &0.2             &0.1     \\
    $I_i$(kg$\cdot$m$^2$)    &7.5e-02         &8.7e-02     &8.1e-02        \\[2pt]
    \hline\hline
  \end{tabular}
\end{table}

\begin{table}[htbp]
  \centering
  \caption{Dynamic parameters of the flexible structure}
  \label{ttab:structure}
  \begin{tabular}{c@{\qquad\qquad\quad}c@{\qquad\qquad\quad}c}
    \hline\hline
    Physical information               & Value    \\ \hline
    Length $L$(m)                      & 10       \\
    Young's modulus(MPa)               & 24.5     \\
    Area $A$(m$^2$)                    & 1        \\
    Area moment of inertia $I$(m$^4$)  & 2.08e-02   \\
    Density $\rho$(kg/m$^3$)           & 122        \\[2pt]
    \hline\hline
  \end{tabular}
\end{table}

\begin{table}[htbp]
  \centering
  \caption{MD-H parameters of branch 1-2 and branch 1-3}
  \label{tab:DH-transformation}
  \begin{tabular}{cccccc}
    \hline\hline
    Branch & Link & $\alpha_{i-1}$(rad) & $a_{i-1}$(m) & $d_i$(m) & $\theta_i$(rad) \\
    \hline
    \multirow{5}{*}{1-2}
     & 0 & 0 & 0 & $l_1$ & 0 \\
     & 1 & $\pi/2$ & 0 & 0 & $\theta_1$ \\
     & 2 & 0 & $l_2$ & 0 & $\theta_2$ \\
     & 3 & 0 & $\sqrt{3}l_3$ & 0 & $\theta_3$ \\
     & 4 & 0 & $l_4$ & 0 & $\theta_4$ \\
    \hline
    \multirow{6}{*}{1-3}
     & 0 & 0 & 0 & $l_1$ & 0 \\
     & 1 & $\pi/2$ & 0 & 0 & $\theta_1$ \\
     & 2 & 0 & $l_2$ & 0 & $\theta_2$ \\
     & 3' & 0 & ${\sqrt{3}}/2l_3$ & 0 & $\pi/2$ \\
     & 5 & 0 & ${3}/{2}l_3$ & 0 & $\theta_5$ \\
     & 6 & 0 & $l_6$ & 0 & $\theta_6$ \\
    \hline\hline
  \end{tabular}
\end{table}

\begin{table}[htbp]
  \centering
  \caption{The joint angles of single caterpillar gait period}
  \label{tab:walking}
  \begin{tabular}{cccccc}
    \hline\hline
    t & $\theta_1$(rad) &$\theta_2$(rad) &$\theta_3$(rad) &$\theta_4$(rad) &$\theta_5,\theta_6$ (rad) \\
    \hline
    $t_0$  &$\pi/2$   &$-\pi/2$  &$-\pi/2$   &$\pi/2$ & 0      \\
    $t_1$  &$\pi/3$   &$-\pi/6$  &$-0.456\pi$   &$0.289\pi$ & 0      \\
    $t_2$  &0   &0 &0   &0 & 0      \\
    $t_3$  &$0.289\pi$   &$-0.456\pi$  &$-\pi/6$   &$\pi/3$ & 0      \\
    $t_e$  &$\pi/2$   &$-\pi/2$  &$-\pi/2$   &$\pi/2$ & 0    \\
    \hline\hline
  \end{tabular}
\end{table}

The simulation requires the three-branch walking robot to complete four consecutive caterpillar gait cycles along the positive $x_I$ direction, with a gait period of $t_e-t_0=2T = 6~\text{s}$. The initial contact point is set at $x_r=5~\text{m}$ from the fixed end, and the first five bending modes ($m=5$) of the flexible beam are incorporated into the dynamic model. Regarding the trajectory planning defined in \eqref{boundary-conditions}, the baseline parameters are selected as:
$
\bm{\psi}_{nom} = [a_{15}, a_{25}, \lambda_1, \lambda_2]^{\top} = [0.3, 0.3, 0.0001, 0.0001]^{\top}
$.

To verify the impact of vibration-induced motion degradation, a classical PD controller is applied to the SRSS with a high control frequency of 100Hz. The fixed control gains are set as:
\begin{equation}
  \left\{
    \begin{aligned}
    \bm{k}_p &= [10, 10, 10, 10, 10, 10]^{\top} \\
    \bm{k}_d &= [3, 3, 3, 3, 3, 3]^{\top}.
    \end{aligned}
  \right.
\end{equation}

The proposed AFOC is implemented to achieve superior transient and steady-state motion performance despite persistent structural vibrations. The online optimization problem is solved at each control step using the CVXPY solver in Python. The weighting matrices and regularization parameter in the cost function are configured as $\bm{Q}_e=2000\bm{I}_6$, $\bm{Q}_d=200\bm{I}_6$, and $\lambda_r=1\times10^{-9}$. The search space for the adaptive gains is bounded by the following limits:

\begin{equation}
  \left\{
    \begin{aligned}
    \bm{k}_{p,\min} &= [50, 50, 50, 50, 50, 50]^{\top} \\
    \bm{k}_{d,\min} &= [10, 10, 10, 10, 10, 10]^{\top} \\
    \bm{k}_{p,\max} &= [100, 100, 100, 100, 100, 100]^{\top} \\
    \bm{k}_{d,\max} &= [50, 50, 50, 50, 50, 50]^{\top}.
    \end{aligned}
  \right.
\end{equation}

A standard NMPC framework was employed as a dynamic benchmark. The control problem is formulated as a QP over a prediction horizon $N$, subject to linearized rigid-body dynamics and physical constraints. The cost function is defined to minimize tracking errors and control effort:
\begin{equation}
J = \sum_{t=t_k}^{N_m-1} \left( \eta_{\text{pos}}\|\bm{e}(t) \|^2 + \eta_{\text{vel}}\| \dot{\bm{e}}(t) \|^2 + \eta_{\tau}\| \bm{\tau}(t) \|^2 \right)
\end{equation}
subject to the actuation limits $\bm{\tau}_{\min} \preceq \bm{\tau}_k \preceq \bm{\tau}_{\max}$. The detailed parameter settings are listed in Table \ref{tab:merged_params}.

Additionally, the DDPG algorithm trains the planning policy over 40,000 time steps to validate the efficacy of the proposed behavior-aware hybrid planning and control framework.
To ensure the policy captures sufficient dynamic evolution, each training episode is configured to cover a duration of 4 complete gait cycles (equivalent to $8T$).
The action space defined by the actor network is normalized to $\mathcal{A} \in [-1, 1]$.
These output actions represent relative deviations that are scaled and superimposed onto the nominal baseline parameters defined in Section \ref{Behavior}.
The scaling factors are set to 0.5 for the polynomial coefficients and 0.2 for the cosine coefficients, respectively, ensuring that the exploration remains within a physically feasible neighborhood of the baseline trajectory.
The network architecture for both the actor and critic comprises two hidden layers with 400 and 300 units, respectively. The specific hyperparameters for the training process and the coefficients for the reward function are detailed in Table~\ref{tab:hyperparameters}.

PSO was introduced as a comparative benchmark to evaluate the performance of an offline global optimization approach.
The search space is bounded to prevent numerical divergence, with polynomial coefficients $a_{15}, a_{25} \in [-2, 2]$ and cosine coefficients $\lambda_1, \lambda_2 \in [-10, 10]$.
The cost function is defined as~\cite{Yang2023}:
\begin{equation}
J(\bm{\vartheta}) = \frac{\max(|w(t)|)}{w_{\text{ref}}} + \frac{\max(|\ddot{\bm{\theta}}(t)|)}{\ddot{\theta}_{\text{ref}}} + w_{\text{pen}} \cdot P(\bm{\theta})
\end{equation}
where $w_{\text{ref}} = 0.005$ m and $\ddot{\theta}_{\text{ref}} = \pi$ rad/s$^2$ serve as normalization factors. The term $P(\bm{\vartheta})$ acts as a penalty function, strictly penalizing violations of joint limits $\theta_i \in [-\pi, \pi]$ and the velocity threshold $\dot{\theta}_{\text{limit}} = 2.5$ rad/s. A high penalty weight of $w_{\text{pen}} = 10^4$ is applied to force the swarm to converge within the feasible kinematic region. The specific hyperparameters used for the PSO initialization are detailed in Table \ref{tab:merged_params}.

\begin{table}[htbp]
\centering
\caption{Coefficients for DDPG Training}
\label{tab:hyperparameters}
\renewcommand{\arraystretch}{1.2}
\begin{tabular}{llc}
\hline\hline
{Category} & {Parameter (Symbol)} & {Value} \\ \hline
\multirow{8}{*}{Training}
 & Learning Rate & $3 \times 10^{-4}$ \\
 & Hidden Layers & $[400, 300]$ \\
 & Replay Buffer Capacity & $1 \times 10^{6}$ \\
 & Batch Size & 64 \\
 & Action Noise ($\sigma$) & 0.1 \\  
 & Soft Update Factor & $5 \times 10^{-3}$ \\
 & Discount Factor ($\gamma$) & 0.95 \\
 & Optimizer & Adam \\ \hline
\multirow{8}{*}{Reward}
 & Vibration Scaling ($\alpha_{\text{vib}}$) & $1 \times 10^{6}$ \\
 & Kinetic Energy Weight ($\lambda_{\dot{w}}$) & $0.1$ \\
 & Smoothness Penalty ($\eta_{\text{sm}}$) & $0.5$ \\
 & Deviation Penalty ($\eta_{\text{dev}}$) & $0.1$ \\
 & Acceleration Penalty ($\eta_{\text{acc}}$) & $0.05$ \\
 & Stability Constant ($\epsilon$) & $1 \times 10^{-12}$ \\ 
 & Precision Bonus ($r_{\text{bonus}}$) & $2.0$ \\ 
 & Max Steps per Episode ($M_{\text{step}}$) & 8 \\ \hline 
 \multirow{7}{*}{Physical}
  & Energy Threshold ($\delta_{\text{E}}$) & $8 \times 10^{-6}$ \\
  & Energy Bonus ($C_{\text{bonus}}$) & 2.0 \\
  & Self Collision Threshold ($\delta_{\text{self}}$) & 0.002 m \\
  & Beam Collision Threshold ($\delta_{\text{beam}}$) & 0.003 m \\
  & Beam Offset ($z_{\text{offset}}$) & -0.05 m \\
  & Collision Penalty ($r_{\text{coll}}$) & -15.0 \\
  & Failure Penalty ($r_{\text{fail}}$) & -200.0 \\
  \hline \hline
\end{tabular}
\end{table}

\begin{table}[h]
\centering
\caption{Parameter Settings for NMPC Benchmark and PSO}
\label{tab:merged_params}
\renewcommand{\arraystretch}{1.2} 
\begin{tabular}{llcc} 
\hline\hline
Category & Parameter & Symbol & Value \\ \hline
\multirow{5}{*}{NMPC }
  & Prediction Horizon & $N_m$ & 15 \\
  & Position Weight & $\eta_{\text{pos}}$ & 50 \\
  & Velocity Weight & $\eta_{\text{vel}}$ & 50 \\
  & Control Weight & $\eta_{\tau}$ & $10^{-5}$ \\
  & Torque Limit & $\tau_{\max}$ & 50 Nm \\ \hline
\multirow{4}{*}{PSO}
  & Population Size & $N_{\text{pop}}$ & 48 \\
  & Max Iterations & $T_{\text{max}}$ & 2000 \\
  & Inertia Weight & $v$ & 0.7 \\
  & Learning Factors & $c_1, c_2$ & 1.5 \\ \hline\hline
\end{tabular}
\end{table}

The numerical simulation results comparing these approaches are presented as follows:

\begin{figure}[htbp]
  \centering
  \includegraphics[width=0.48\textwidth]{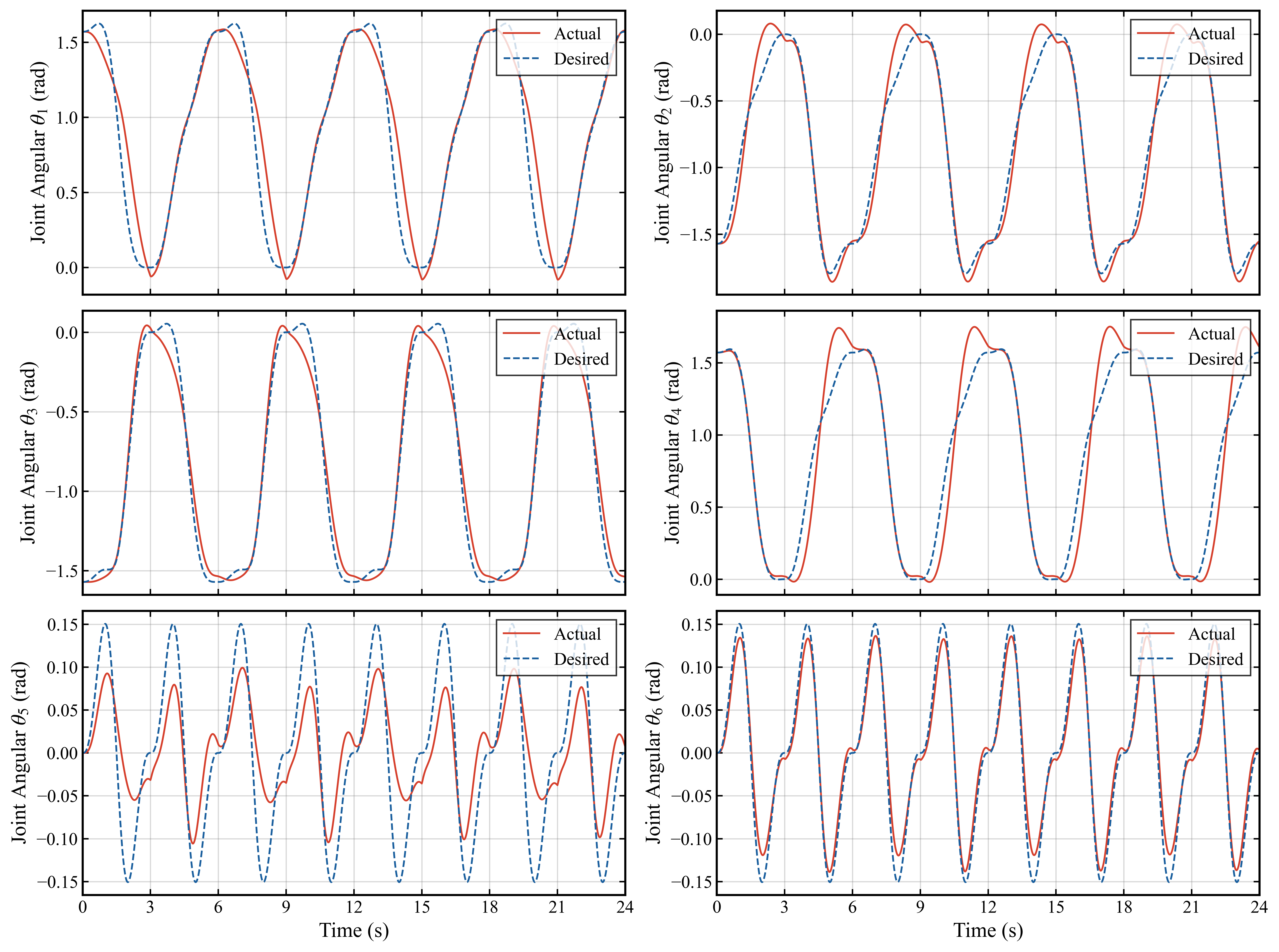}
  \caption{The motion performance of PD controller and the vibration at position $x$ of the beam}
  \label{ffig:PD_controller}
\end{figure}

\begin{figure}[htbp]
  \centering
  \includegraphics[width=0.5\textwidth]{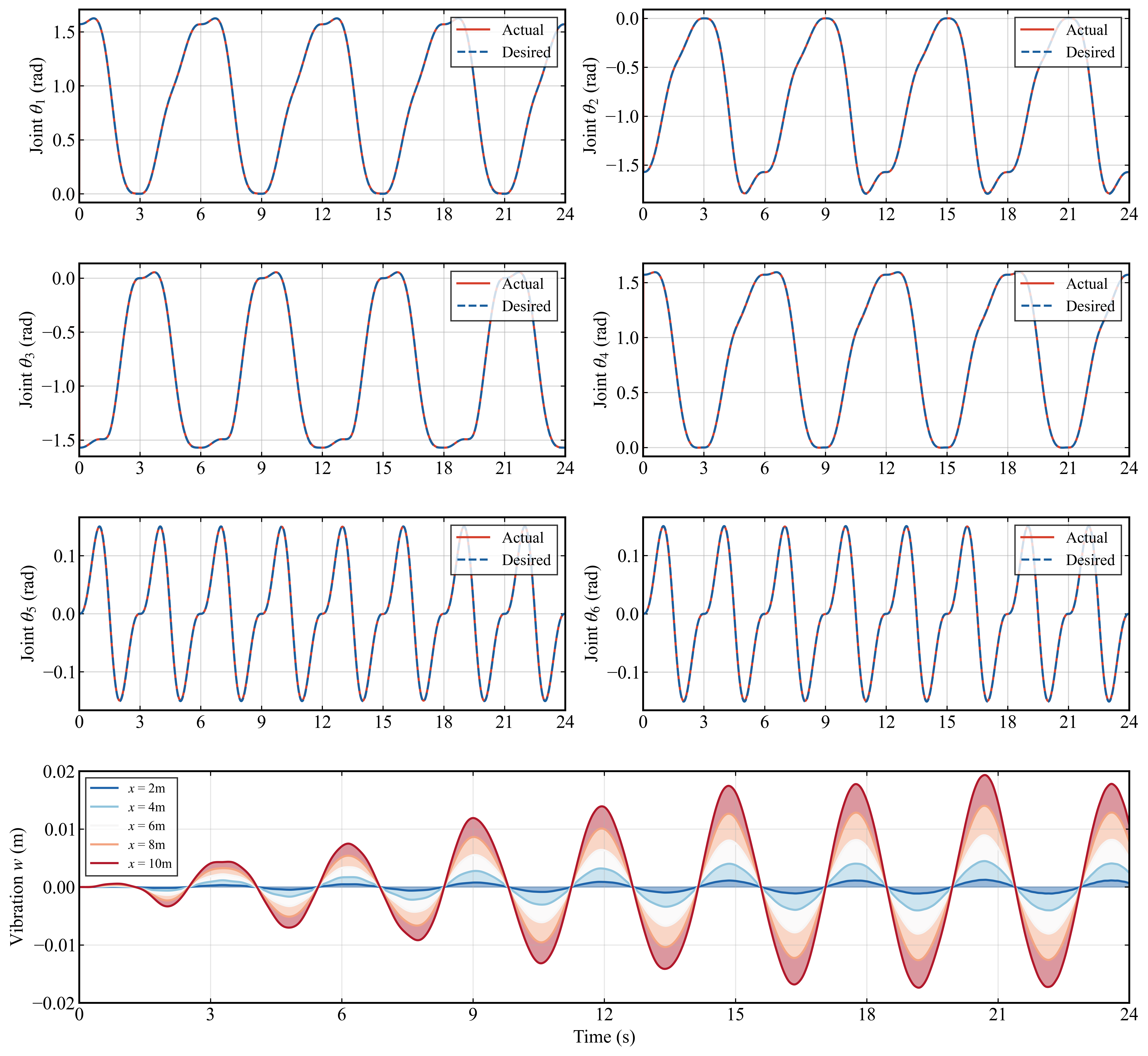}
  \caption{The motion performance of AFOC and the vibration at position $x$ of the beam}
  \label{ffig:AFOC}
\end{figure}

\begin{figure}[htbp]
  \centering
  \includegraphics[width=0.5\textwidth]{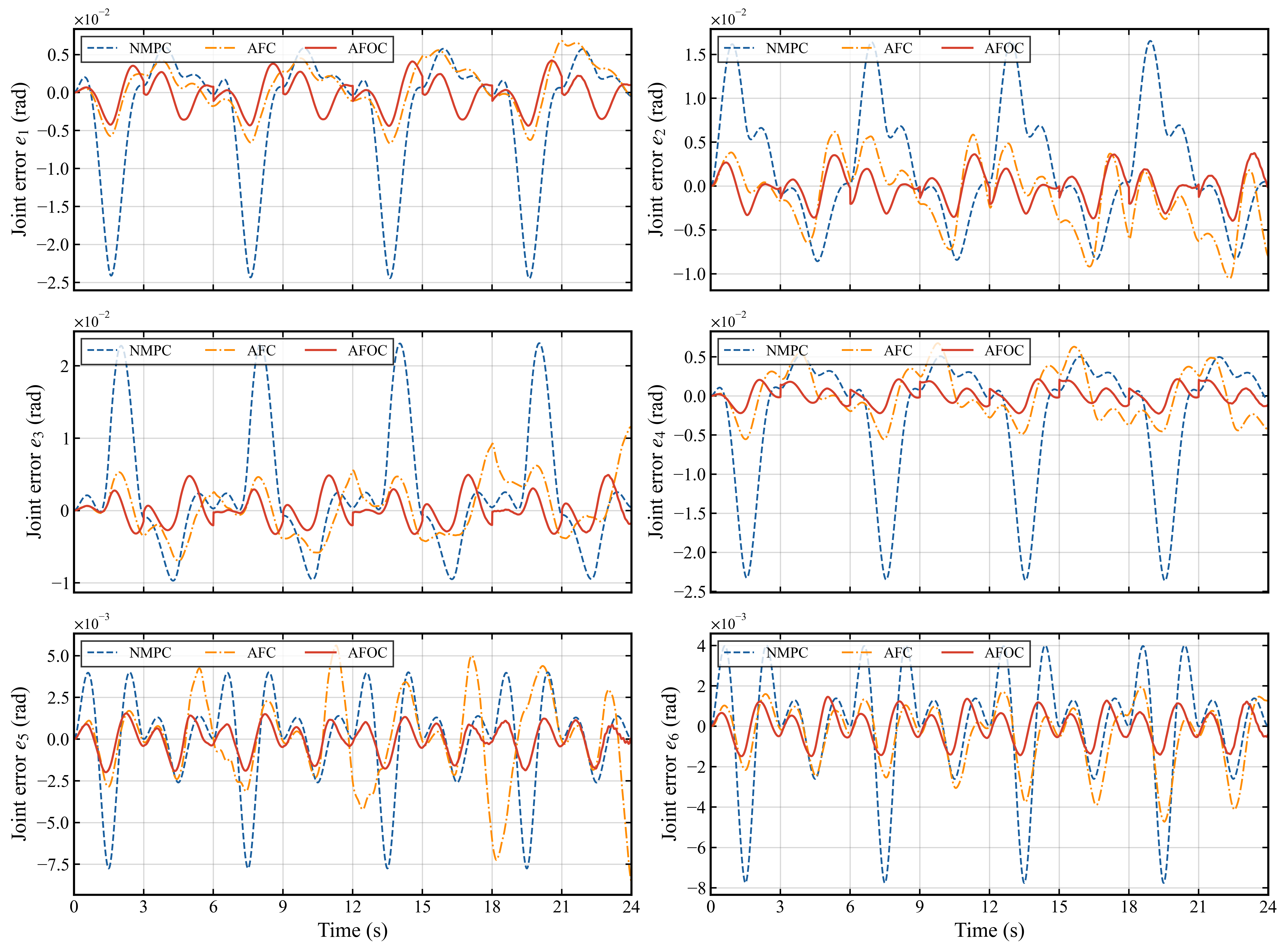}
  \caption{Error trajectories on six joints}
  \label{ffig:error}
\end{figure}

\begin{figure}[htbp]
  \centering
  \includegraphics[width=0.5\textwidth]{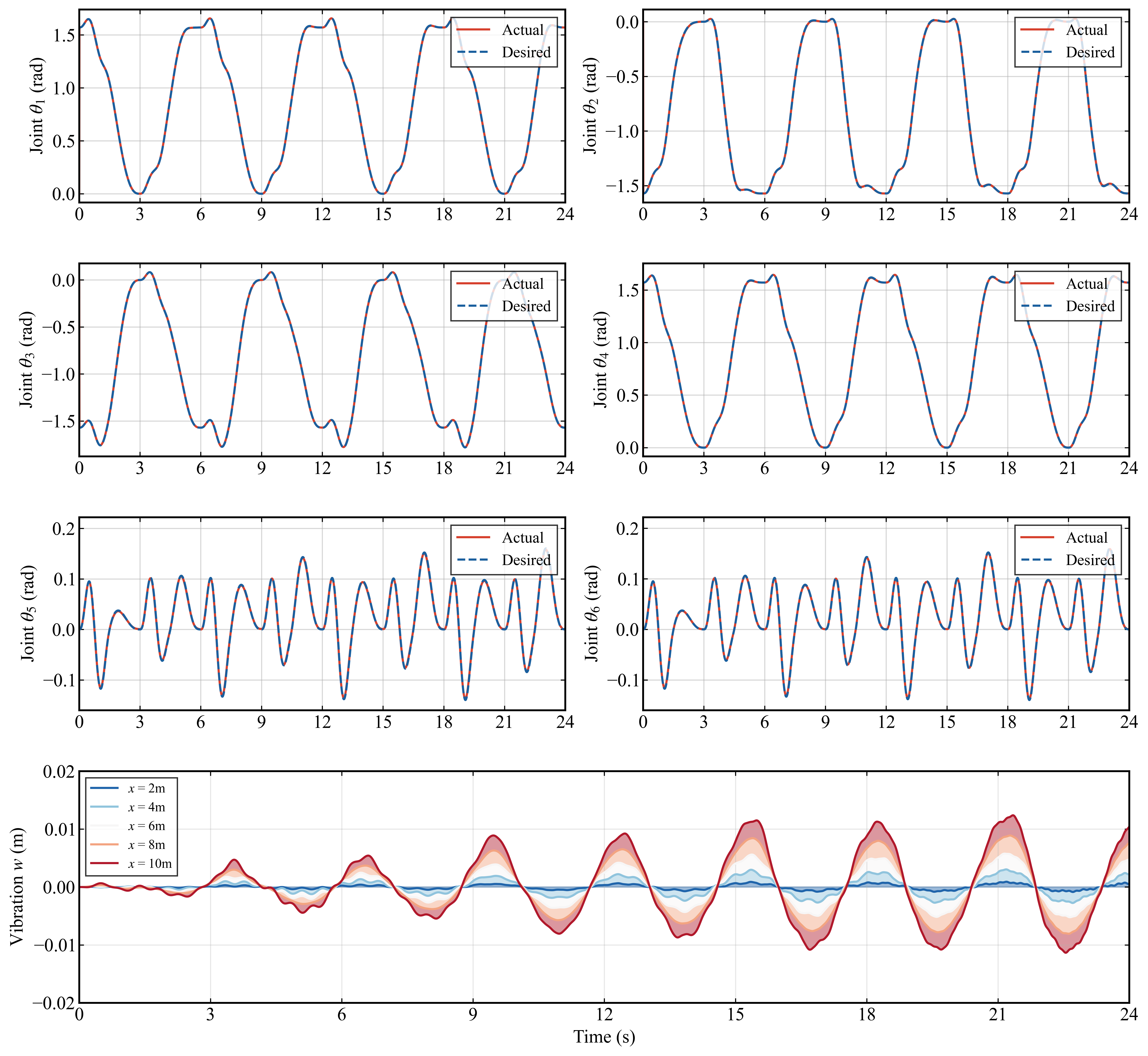}
  \caption{The motion performance of behavior-aware planning and control method and the vibration at position $x$ of the beam}
  \label{ffig:RL}
\end{figure}

\begin{figure}[htbp]
  \centering
  \includegraphics[width=0.5\textwidth]{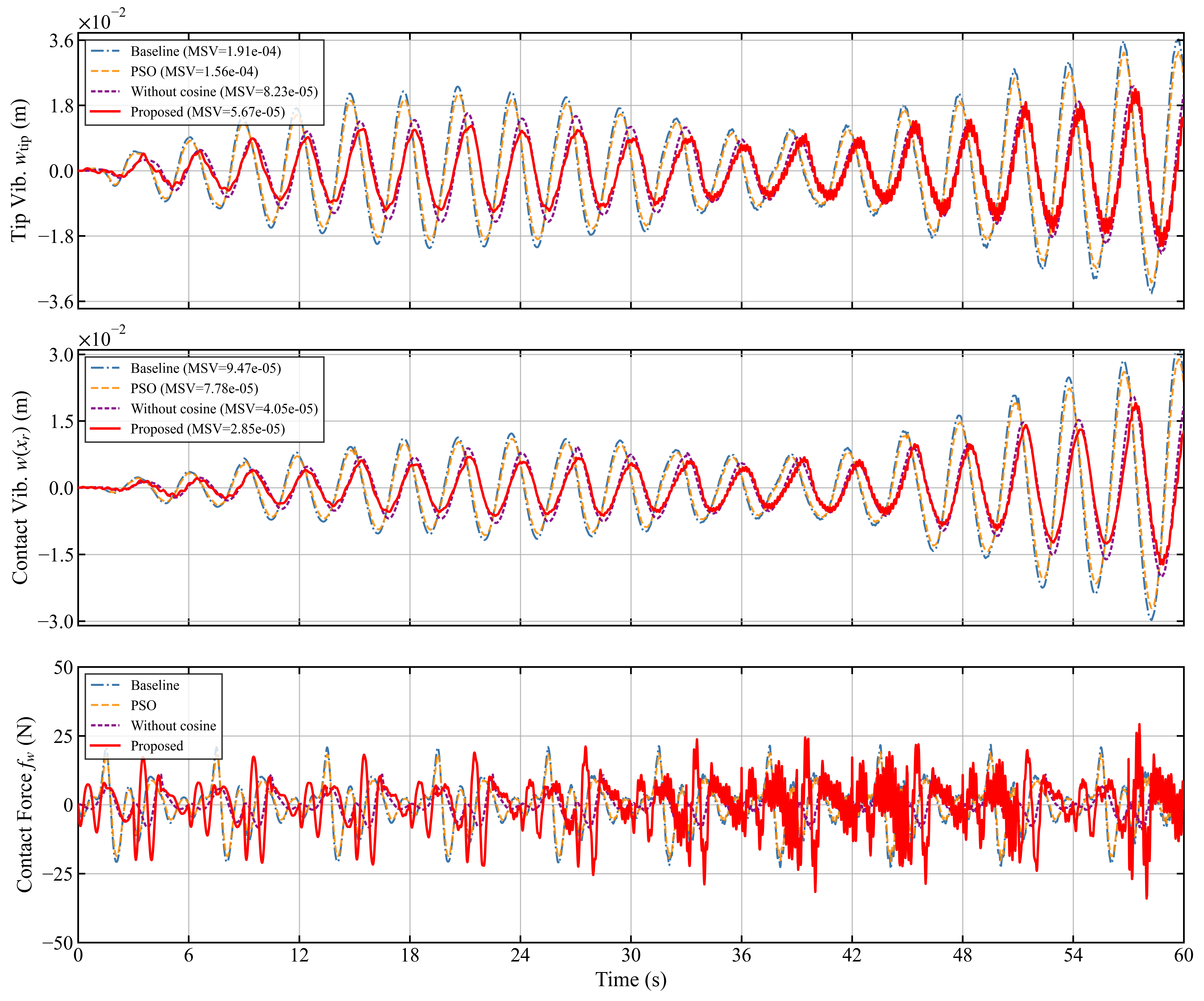}
  \caption{Comparison of vibration and contact force}
  \label{ffig:comparison_results}
\end{figure}

\begin{figure}[htbp]
  \centering
  \includegraphics[width=0.5\textwidth]{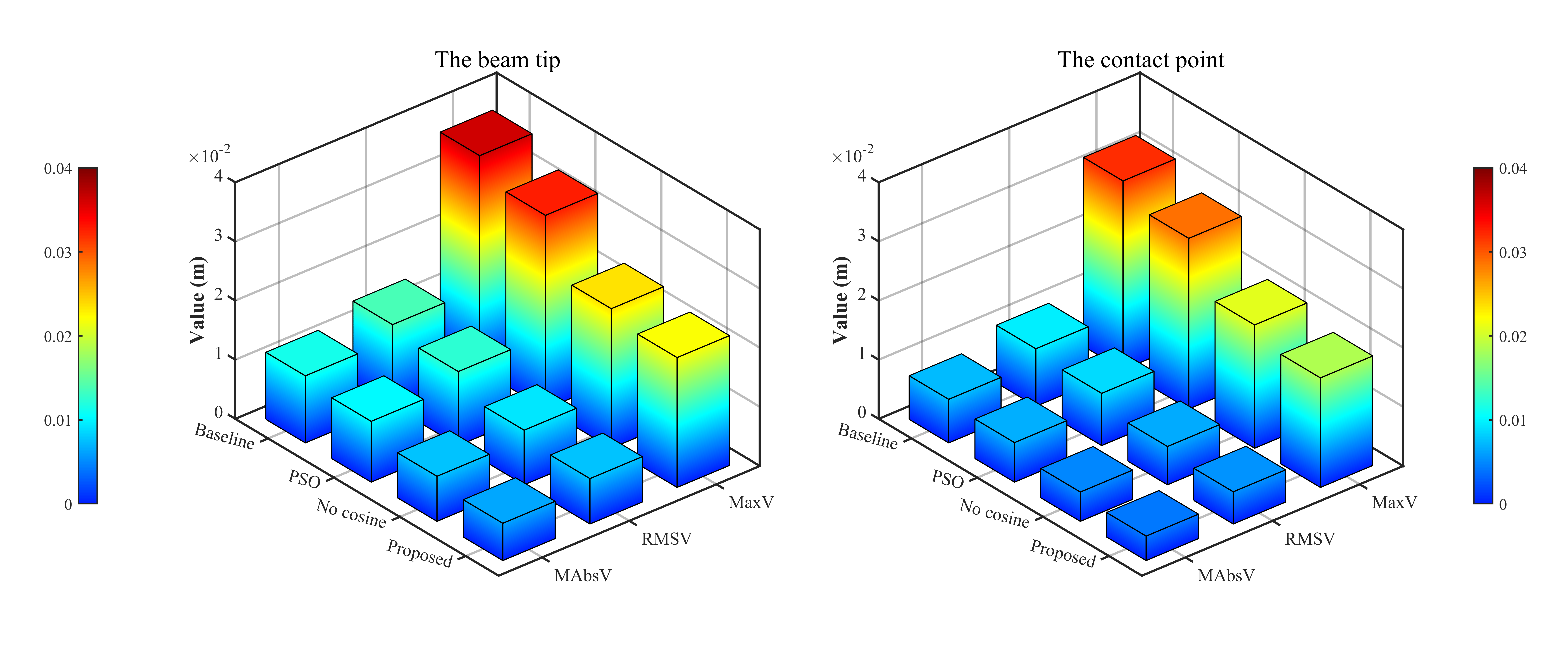}
  \caption{Vibration suppression performance with different methods}
  \label{ffig:combined_vibration}
\end{figure}

\begin{figure*}
  \centering
  \includegraphics[width=0.99\textwidth]{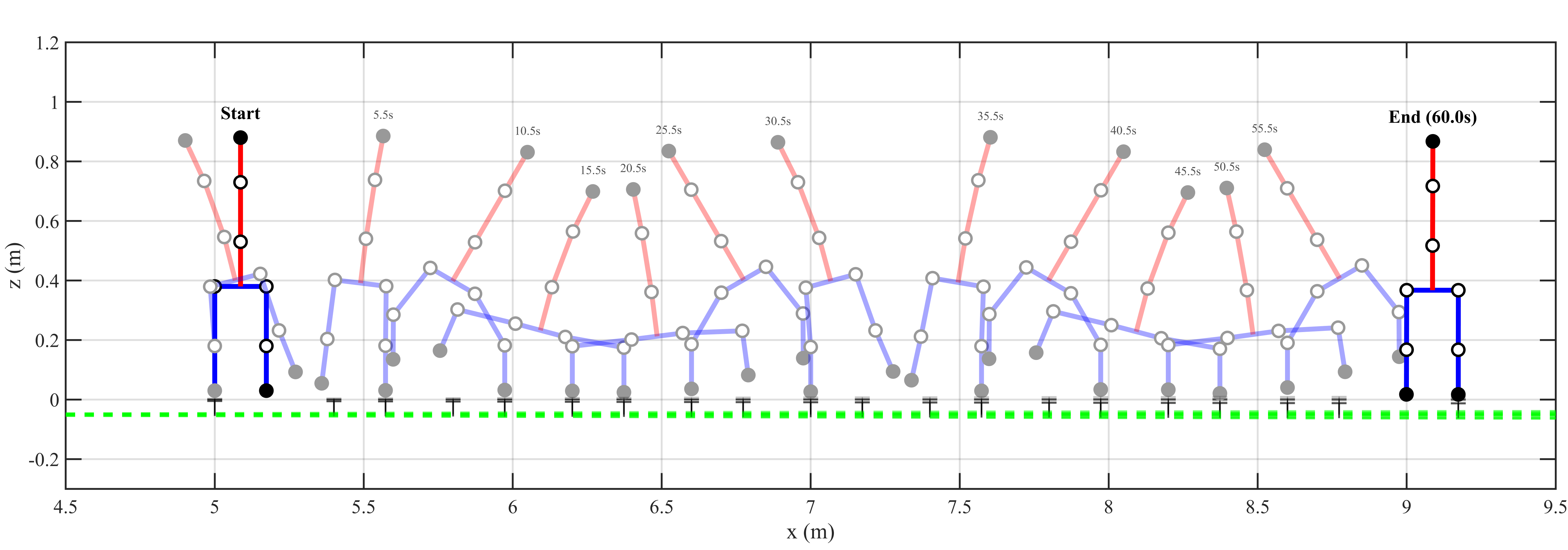}
  \caption{Snapshots of the walking robot-structure system at different time instants}
  \label{ffig:walking_snapshots}
\end{figure*}

As illustrated in the exemplary scenario in Fig.~\ref{ffig:PD_controller}, it is evident that persistent structural vibration $w$ prevents classical control laws, such as the PD controller, from maintaining satisfactory motion performance, thereby increasing joint motion errors. This outcome validates the issue of vibration-induced motion degradation.

The motion performance of the proposed AFOC and the corresponding structural vibrations during the walking process are presented in Fig.~\ref{ffig:AFOC}. Notably, the vibration amplitude exhibits a monotonic increase along the longitudinal coordinate $x$, which is consistent with the physical laws governing flexible beam dynamics. Despite these spatially varying disturbances, the results demonstrate that the controller exhibits superior robustness; it achieves precise motion throughout the entire walking cycle, even without explicit suppression of persistent vibrational disturbances.

Fig.~\ref{ffig:error} illustrates the joint tracking error trajectories for the proposed AFOC, the baseline adaptive feedback control (AFC), and the NMPC benchmark. Complementing this visual analysis, Table~\ref{tab:error_metrics} details the statistical metrics, including mean absolute error (MAbsE), mean squared error (MSE), root mean squared error (RMSE), and maximum absolute error (MaxE).
Evidence from both the time-domain response in Fig.~\ref{ffig:error} and tabulated data in Table~\ref{tab:error_metrics} demonstrates that AFOC achieves superior tracking accuracy, yielding the lowest error values across all six joints. The NMPC strategy exhibits the poorest performance, producing residual errors higher than even the baseline AFC. This degradation stems primarily from NMPC's reliance on a rigid-body prediction model; the discrepancy between this nominal model and the actual flexible dynamics exacerbates rather than mitigates motion deviations.
Additionally, the total simulation time rises from 9 s for AFOC to 117 s for NMPC, an approximate 13-fold increase. Such a heavy computational burden renders the NMPC paradigm unsuitable for practical on-orbit implementation, where onboard resources necessitate highly efficient allocation strategies~\cite{Xia2023}. These findings confirm that the proposed solver achieves a superior balance between robust, high-precision motion and computational feasibility.
\begin{table}[htbp]
  \centering
  \caption{Motion performance with different methods}
  \label{tab:error_metrics}
  \begin{tabular}{lcccc}
    \hline\hline 
    Method & MAbsE (rad) & MSE (rad$^2$) & RMSE (rad) & MaxE (rad) \\
    \hline       
    NMPC & $4.30 \times 10^{-3}$ & $4.80 \times 10^{-5}$ & $6.93 \times 10^{-3}$ & $2.45 \times 10^{-2}$ \\
    AFC  & $2.50 \times 10^{-3}$ & $1.02 \times 10^{-5}$ & $3.20 \times 10^{-3}$ & $1.16 \times 10^{-2}$ \\
    AFOC & $1.20 \times 10^{-3}$ & $2.58 \times 10^{-6}$ & $1.60 \times 10^{-3}$ & $4.90 \times 10^{-3}$ \\
    \hline\hline 
  \end{tabular}
\end{table}

As illustrated in Fig.~\ref{ffig:RL}, the controller maintains high-precision motion of the desired gait trajectories. It is particularly noteworthy that although joints 5 and 6 are nominally stationary in the standard gait cycle, they are strategically recruited by the planning algorithm to participate in the vibration suppression loop. A comparative analysis of Fig.~\ref{ffig:RL} and Fig.~\ref{ffig:AFOC} reveals that the system actively harnesses the coupling energy from joint actuation to perform work on the flexible beam. This intelligent energy interaction effectively suppresses and dissipates the accumulated elastic potential energy within the structure without compromising locomotion stability. The simulation results validate the efficacy of the proposed active dynamic vibration suppression strategy.

Furthermore, we evaluate the long-term stability and temporal generalization capabilities by applying the policy trained on short 4-period episodes ($8T$) directly to an extended 60-second ($10$-period) task.
The time-history responses of the beam tip vibration $w_{\mathrm{tip}}$, contact point vibration $w(x_r)$, and contact interaction force $f_w$ are presented in Fig.~\ref{ffig:comparison_results}. 
To further quantify this advantage, Fig.~\ref{ffig:combined_vibration} compares the key statistical metrics for both tip and contact vibrations across the four methods. 
Fig.~\ref{ffig:walking_snapshots} provides a visual sequence of the walking robot-structure system at different time instants, illustrating the coordinated motion generated by the proposed framework.

While the PSO algorithm, optimized for the nominal $4$-period task, was applied to this extended scenario, it yielded only marginal improvement over the baseline, reducing the contact vibration mean squared vibration (MSV) from $1.91\times 10^{-4}$ to $1.56\times 10^{-4}$. This degradation highlights the inherent limitation of PSO's offline, open-loop nature: the generated fixed reference trajectory lacks the adaptability required to compensate for accumulated residual vibrations and dynamic uncertainties emerging over prolonged operations.
In contrast, the proposed method exhibits superior performance and remarkable generalization. Notably, despite the DRL policy being trained on short episodes of only $4$ gait cycles ($8T$), it maintains robust vibration suppression throughout the extended $10$-cycle ($20T$) test. 
The results clearly indicate that the proposed method achieves  superior vibration metrics, effectively attenuating vibration amplitude, frequency components, and total energy. This confirms that the agent avoids overfitting to specific time windows and instead acquires a transferable behavior-aware policy. By actively perceiving the structural state, the planner performs adaptive micro-adjustments to joint trajectories, thereby sustaining the suppression effect over the long term.

\begin{discussion}
A comparative analysis across the baseline, PSO, the no cosine strategy, and the proposed method quantifies the performance boundaries of purely polynomial optimization. While the no cosine strategy outperforms PSO, reducing the MSV to $8.23\times10^{-5}$ and mitigating contact force fluctuations, it exhibits an inherent optimization limit. In contrast, the results demonstrate that only by prudently incorporating cosine modulation terms can this saturation point be broken.
The proposed method drives the MSV further down to $5.67\times 10^{-5}$ (a total reduction of $70.3\%$), yet necessitates larger contact force amplitudes compared to the no cosine case. Crucially, this phenomenon does not indicate instability; it signifies the robot's active injection of control energy into the flexible beam to counteract vibration. Functioning as an energy regulator, this interaction paradigm effectively reconciles the trade-off between locomotion and disturbance rejection.
\end{discussion}

\section{Conclusion}

This paper proposes a behavior-aware hybrid framework that  bridges the gap between long-horizon motion planning and online feedback control for SRSS. Unlike conventional decoupled paradigms, our architecture orchestrates a symbiotic relationship between intelligent decision-making and robust execution. By embedding the active vibration suppression objective into the global planning loop, the DRL agent integrates autonomous obstacle avoidance with proactive energy regulation, explicitly exploiting rigid-flexible coupling dynamics. Simultaneously, the AFOC serves as a high-frequency ``active damper'' utilizing online convex optimization to rigorously guarantee stability bounds against unmodeled uncertainties. This synergy effectively reconciles the intrinsic conflict between agile maneuvering and structural stabilization, transforming the walking robot from a source of disturbance into a mechanism for vibration dissipation, with future work directed towards experimental validation and multi-agent collaborative scenarios.

\bibsection*{REFERENCES}
\def\refname{}

%

\end{document}